\pdfoutput=1
\documentclass[final,5p,times,twocolumn]{elsarticle}

\usepackage{amsmath,amssymb,amsfonts}
\usepackage{graphicx}
\usepackage{booktabs}
\usepackage{multirow}
\usepackage{tabularx}
\usepackage{textcomp}
\usepackage{array}
\usepackage{url}
\usepackage{microtype}
\usepackage{xcolor}
\usepackage[hidelinks]{hyperref}

\hypersetup{
    pdfauthor={Zongwu Xie; Yonglong Zhang; Yifan Yang; Yang Liu; Guanghu Xie},
    pdftitle={PRG-GDRNet: Physics- and Reliability-Guided Monocular Spacecraft 6D Pose Estimation across Hardware-in-the-Loop Domain Gaps}
}

\journal{arXiv preprint}
\biboptions{numbers,sort&compress}
\graphicspath{{figures/}{./}}

\newcommand{\R}{\mathbb{R}}
\newcommand{\T}{\mathbf{T}}
\newcommand{\M}{\mathcal{M}}
\newcommand{\Concat}{\operatorname{Concat}}
\newcommand{\Softmax}{\operatorname{Softmax}}

\newcommand{\IN}{\operatorname{IN}}

\newcommand{\LCN}{\operatorname{LCN}}
\newcommand{\Huber}{\operatorname{Huber}}
\newcommand{\softplus}{\operatorname{softplus}}
\newcommand{\AvgPool}{\operatorname{AvgPool}}
\newcommand{\clip}{\operatorname{clip}}

\begin{document}

\begin{frontmatter}

\title{PRG-GDRNet: Physics- and Reliability-Guided Monocular Spacecraft 6D Pose Estimation across Hardware-in-the-Loop Domain Gaps}

\author[hit]{Zongwu Xie}
\author[hit]{Yonglong Zhang}
\author[hit]{Yifan Yang}
\author[hit]{Yang Liu\corref{cor1}}
\ead{liuyanghit@hit.edu.cn}
\author[hit]{Guanghu Xie}

\cortext[cor1]{Corresponding author}

\affiliation[hit]{organization={State Key Laboratory of Robotics and Systems, Harbin Institute of Technology},
            city={Harbin},
            postcode={150001},
            state={Heilongjiang},
            country={China}}

\begin{abstract}
Monocular six-degree-of-freedom pose estimation of non-cooperative spacecraft is essential for autonomous rendezvous, proximity operations, active debris removal, and on-orbit servicing, yet neural estimators trained exclusively on synthetic renderings suffer severe accuracy drops when transferred to real optical cameras under harsh orbital illumination, specular glare, deep self-shadowing, and image truncation. Generic plug-in attention modules often appear beneficial on synthetic benchmarks while overfitting synthetic appearance statistics and degrading cross-domain transfer. This study proposes a physics- and reliability-guided geometry-driven pose network that upgrades dense geometry-guided regression strictly under synthetic-only training, without target-domain images or test-time adaptation. Three tightly coupled mechanisms are introduced with a total overhead of only 0.99 million parameters (+2.4\%) over a modern convolutional baseline. First, an illumination-invariant structural geometry refinement module fuses analytic affine-illumination-invariant contrast and normalized gradient cues with instance-normalized anisotropic strip context to preserve silhouettes and elongated appendages across radiometric domain shifts. Second, an auxiliary heteroscedastic uncertainty head learns calibrated dense geometric reliability without additional labels, and feeds a log-reliability key bias into multi-head patch geometric self-attention so that shadowed or specular patches are suppressed before pose regression. Third, a differentiable perspective reprojection self-consistency loop couples dense three-dimensional coordinate predictions with the regressed pose during training at zero inference overhead, and reuses the same reprojection residual together with predicted reliability at test time to output a runtime confidence score without ground truth for guidance, navigation, and control fault gating. Evaluated end-to-end with a real two-dimensional object detector across two public hardware-in-the-loop benchmarks and an upgraded orbital stress benchmark, the proposed network reduces mean pose error on the Spacecraft Pose Estimation Evaluation Dataset Plus lightbox and sunlamp testbeds from 0.6013 to 0.5052 and from 0.5622 to 0.5064, reduces error on the Spacecraft Hardware-In-the-loop Rendezvous Trajectories approach sequence from 0.4828 to 0.3909, and reaches 0.903--0.964 fault-detection area under the receiver operating characteristic curve while running at 74.6 frames per second (28.6 frames per second end-to-end with detection) on a single graphics processor. Principal limitations include reliance on a known three-dimensional target surface model, single-frame inference without temporal filtering, and residual rotational symmetry ambiguity at long range.
\end{abstract}


\end{frontmatter}

\section{Introduction}
\label{sec:introduction}

Autonomous rendezvous, proximity operations, active debris removal, and on-orbit servicing require continuous six-degree-of-freedom (6D) relative pose sensing of non-cooperative resident space objects \cite{acta_pauly_survey,ast_brandonisio2024,acta_rondao_refuelling}. Passive monocular cameras remain the preferred primary navigation sensor for small and medium spacecraft because they impose minimal mass, volume, power, and thermal budgets compared with active light detection and ranging (LiDAR) or stereo payloads \cite{spn,acta_cassinis_validation}. However, recovering accurate 3D rotation and translation from a single spaceborne frame is fundamentally harder than terrestrial object pose estimation. Orbital imagery exhibits extreme dynamic range, abrupt self-shadowing across non-convex spacecraft buses, saturated specular glare from multi-layer insulation (MLI), weak surface texture on large planar panels, elongated low-aspect-ratio appendages, near-symmetric target silhouettes, and partial frustum truncation during close approach \cite{speedplus,spec2021,ast_jawaid2025}.

Compounding these visual hazards is the scarcity of real orbital training imagery annotated with ground-truth 6D poses. Flight-ready vision networks must therefore be trained predominantly or exclusively on physically based synthetic renderings and generalized zero-shot to real optical sensors—a regime rigorously benchmarked by hardware-in-the-loop (HIL) robotic testbeds such as SPEED+ \cite{speedplus,spec2021} and SHIRT \cite{shirt}. Within the broader 6D pose literature, geometry-guided direct regression networks—pioneered by GDR-Net \cite{gdrnet} and modernized by GDRNPP \cite{gdrnpp}—offer a compelling architecture for onboard spacecraft navigation. Rather than regressing pose directly from raw pixels or relying on fragile iterative Perspective-n-Point (PnP) with Random Sample Consensus (RANSAC) \cite{epnp,ransac}, these networks predict dense 2D--3D surface coordinate maps, visible masks, and surface region partitions from a detected region of interest (RoI), and then solve for 6D pose inside a differentiable convolutional Patch-PnP head.

Despite their strong in-domain accuracy, our empirical investigation reveals three structural failure modes when standard geometry-guided networks and generic attention extensions are deployed across real HIL spaceborne domain gaps:
\begin{enumerate}
    \item \emph{Radiometric vulnerability and generic attention overfitting.} Standard convolutional decoders encode synthetic illumination statistics alongside shape cues. Worse, inserting generic spatial-channel attention modules (e.g., CBAM \cite{cbam}, Coordinate Attention \cite{coordatt}, or unguided local-global attention fusion) can yield modest gains on synthetic test sets while systematically overfitting synthetic shading textures and \emph{degrading} accuracy on real HIL imagery.
    \item \emph{Uniform treatment of corrupted geometric correspondences.} Under harsh directional sunlight or MLI glare, dense 3D coordinate predictions remain accurate on well-lit structural anchors yet exhibit large errors inside deep shadows and saturated highlights. Standard Patch-PnP and unguided patch self-attention aggregate all spatial tokens uniformly, allowing corrupted shadow patches to trigger catastrophic near-$180^\circ$ rotational symmetry flips.
    \item \emph{Open-loop pose regression without runtime fault awareness.} Conventional geometry-guided frameworks supervise dense coordinates and final 6D pose independently without enforcing perspective projection consistency between them, and provide no ground-truth-free confidence signal for downstream guidance, navigation, and control (GNC) fault detection and isolation (FDI) or Kalman filter measurement gating \cite{ast_brandonisio2024,ast_dixon2025}.
\end{enumerate}

To resolve all three failure modes strictly in the \emph{synthetic-only domain generalization} setting—using zero target-domain images and zero online test-time adaptation—this paper presents \textbf{PRG-GDRNet} (Physics- and Reliability-Guided Geometry-Driven Pose Network). Built on a ConvNeXt-Tiny \cite{convnext} dense geometry-guided backbone, PRG-GDRNet introduces three physically grounded, mutually reinforcing pillars while adding only $0.99\,\text{M}$ parameters ($+2.4\%$ over GDRNPP):
\begin{itemize}
    \item \textbf{Illumination-Invariant Structural Geometry Refinement (IISGR):} Before dense geometric prediction, an analytic photometric-invariant cue stem extracts multi-scale local contrast normalization (LCN) and normalized gradient orientation/magnitude directly from the input RoI and couples them with instance-normalized multi-scale anisotropic strip convolutions to isolate true spacecraft silhouettes and elongated appendages from radiometric domain shifts.
    \item \textbf{Heteroscedastic Geometric Reliability and Reliability-Gated Patch Self-Attention (HetRel + RG-PGSA):} A lightweight auxiliary branch predicts per-pixel log-uncertainty supervised via a hybrid heteroscedastic Laplace negative log-likelihood \cite{kendall2017} requiring zero extra annotations. The resulting calibrated reliability map enters Patch-PnP both as an explicit channel and as a per-head learnable log-reliability key bias inside multi-head self-attention, actively suppressing shadowed and specular tokens during global geometric consensus.
    \item \textbf{Differentiable Physical Reprojection Loop and Zero-GT GNC Confidence (PhyReproj + $c_{\mathrm{GNC}}$):} During training, predicted dense 3D surface coordinates are projected onto the image plane using the network's own predicted 6D pose and camera intrinsics, imposing a reliability-weighted Huber reprojection self-consistency loss at zero inference cost. At runtime, the exact same 3D-to-2D projection residual is combined with foreground reliability to produce a bounded, zero-ground-truth GNC confidence score $c_{\mathrm{GNC}}\in[0,1]$ that flags symmetry flips and optical faults for navigation filter gating.
    \item \textbf{Comprehensive HIL and Realistic Orbital Stress Validation:} We conduct controlled, multi-seed, real-detector (FCOS-ResNet50-FPN \cite{fcos}) evaluations across SPEED+ v2 (\texttt{lightbox}, \texttt{sunlamp}), SHIRT v1 (\texttt{roe1}, \texttt{roe2}), and an upgraded single-target spacecraft benchmark (\texttt{MYDATA}) featuring newly rendered physically based orbital stress scenarios (\texttt{EarthLimb}, \texttt{CloseTrunc}, \texttt{EclipseGlare}) and zero-shot testing on real laboratory mockup photographs. Controlled comparisons against generic attention baselines (\texttt{CBAM}, \texttt{CoordAtt}, and unguided attention) and factorial ablations prove that all three physics-and-reliability pillars are strictly necessary and synergetic across real optical domain gaps.
\end{itemize}

\section{Related Work}
\label{sec:related_work}

\subsection{Monocular Geometry-Guided 6D Object Pose Estimation}
\label{subsec:rw_pose}

Deep monocular 6D pose estimation has evolved along three principal paradigms: direct pose regression, sparse keypoint voting, and dense 2D--3D correspondence estimation. Early end-to-end systems such as PoseCNN \cite{posecnn} decoupled center localization and quaternion regression, while SingleShotPose \cite{singleshotpose} and PVNet \cite{pvnet} predicted 2D projections of 3D bounding-box corners or pixel-wise voting vectors before invoking RANSAC-PnP \cite{epnp,ransac}. Dense correspondence frameworks—including CDPN \cite{cdpn}, Pix2Pose \cite{pix2pose}, and DPOD \cite{dpod}—demonstrated that predicting pixel-wise 3D object coordinates improves occlusion robustness over sparse keypoints. Subsequent methods addressed symmetries and surface ambiguity through compact fragment distributions (EPOS \cite{epos}), hierarchical binary surface encodings (ZebraPose \cite{zebrapose}), continuous learned surface embeddings (SurfEmb \cite{surfemb}), perspective flow aggregation (PFA \cite{pfa}), and multi-scale residual correlation (MRC-Net \cite{mrcnet}).

GDR-Net \cite{gdrnet} bridged dense correspondence estimation and end-to-end optimization by feeding predicted dense 3D coordinates, surface region probabilities, and visible masks into a learned Patch-PnP network that regresses continuous 6D rotation \cite{rotation6d} and Scale-Invariant Translation Estimation (SITE) targets without non-differentiable RANSAC at test time. GDRNPP \cite{gdrnpp} further strengthened this paradigm with a ConvNeXt backbone \cite{convnext}, strong domain randomization, and refined geometric heads, achieving state-of-the-art performance on terrestrial benchmarks.

\emph{Gap addressed:} Existing terrestrial geometry-guided networks \cite{gdrnet,gdrnpp,cdpn,zebrapose} assume relatively benign Lambertian illumination, treat all predicted foreground pixels as equally trustworthy during Patch-PnP aggregation, and supervise dense geometry and final pose in separate open-loop branches. Consequently, under severe orbital illumination shift, specular MLI saturation, and hard shadows, corrupted dense predictions propagate unchecked into Patch-PnP and produce confident yet severely erroneous poses. PRG-GDRNet directly addresses these limitations by embedding affine-illumination-invariant structural cues before dense prediction, explicitly modeling pixel-wise geometric reliability to gate Patch-PnP self-attention, and closing the training loop with differentiable perspective reprojection consistency.

\subsection{Spacecraft Pose Estimation across Sim-to-Real Domain Gaps}
\label{subsec:rw_spacecraft}

Monocular spacecraft pose estimation was catalysed by Sharma and D'Amico's Spacecraft Pose Network (SPN) \cite{spn} and standardized across realistic optical domain shifts by the SPEED+ dataset \cite{speedplus} and the ESA--Stanford Satellite Pose Estimation Competition 2021 (SPEC2021) \cite{spec2021}. SPEED+ evaluates synthetic-trained models on physical HIL imagery acquired inside the Testbed for Rendezvous and Optical Navigation (TRON) under diffuse Earth-albedo simulation (\texttt{lightbox}) and harsh direct solar lamp illumination (\texttt{sunlamp}). Park and D'Amico subsequently introduced SHIRT \cite{shirt}, extending TRON validation to continuous rendezvous trajectories (\texttt{roe1} and \texttt{roe2}) suited for coupled navigation filtering. Recent comprehensive reviews \cite{acta_pauly_survey} identify sim-to-real generalization, harsh illumination robustness, and onboard uncertainty quantification as the central open challenges preventing flight deployment.

A growing body of aerospace literature has pursued diverse remedies. On-ground hardware validation and validated synthetic rendering pipelines were demonstrated by Pasqualetto Cassinis et al. \cite{acta_cassinis_validation} and Bechini et al. \cite{acta_bechini_dataset}. To resist illumination shift, Bechini et al. \cite{acta_bechini_lines} coupled lightweight convolutional detectors with classical line-segment geometry for relative pose initialization, Rondao et al. \cite{acta_rondao_refuelling} evaluated convolutional architectures for autonomous space refuelling, and Khalil et al. \cite{acta_khalil2025} proposed hybrid deep architectures for space docking. Jawaid et al. \cite{ast_jawaid2025} explored event--RGB sensor fusion to mitigate extreme solar glare, though requiring additional neuromorphic hardware. Meanwhile, SPNv2 \cite{spnv2} combined multi-task learning with online self-supervised domain adaptation on unlabeled target-domain frames, and Brandonisio et al. \cite{ast_brandonisio2024} demonstrated closed-loop AI-aided image-based GNC for autonomous inspection where measurement rejection is critical for filter stability. Complementarily, Dixon et al. \cite{ast_dixon2025} applied deep evidential regression to quantify pose uncertainty for satellite navigation.

\emph{Gap addressed:} Prior spaceborne methods either rely on sparse keypoint/line heuristics that break under heavy truncation \cite{acta_bechini_lines,spnv2}, require specialized non-standard sensors \cite{ast_jawaid2025}, or assume access to unlabeled target-domain imagery for unsupervised domain adaptation / online refinement \cite{spnv2,spec2021}. Moreover, dense geometry-guided direct regression (\texttt{GDR-Net}/\texttt{GDRNPP}) has rarely been rigorously stress-tested across public HIL spacecraft benchmarks with realistic 2D detectors and coupled GNC fault-gating metrics. PRG-GDRNet fills this gap by delivering a strictly synthetic-only, single-frame, dense-geometry RGB estimator validated across SPEED+, SHIRT, and realistic orbital stress benchmarks, complete with a physically grounded zero-GT confidence score ready for closed-loop GNC gating.

\subsection{Attention Mechanisms, Heteroscedastic Reliability, and Physical Consistency}
\label{subsec:rw_attn}

Generic attention modules such as Squeeze-and-Excitation (SE) \cite{senet}, CBAM \cite{cbam}, and Coordinate Attention \cite{coordatt} recalibrate convolutional feature maps via global pooling, while multi-head self-attention \cite{transformer} enables long-range token interaction. In cross-domain vision, normalization statistics also play a decisive role: Instance Normalization (IN) \cite{instancenorm} suppresses per-image radiometric style shifts, whereas Group Normalization (GN) \cite{groupnorm} stabilizes small-batch training without batch-statistic drift across domains. For reliability modeling, Kendall and Gal \cite{kendall2017} formulated heteroscedastic aleatoric uncertainty by jointly predicting observation error and log-variance, enabling networks to attenuate inherently ambiguous pixels without ground-truth uncertainty labels.

\emph{Gap addressed:} Plug-and-play spatial-channel attention modules \cite{senet,cbam,coordatt} operate purely on appearance-entangled feature amplitudes and lack both photometric invariance and geometric reliability awareness; as our controlled HIL benchmarks will demonstrate, they frequently degrade zero-shot sim-to-real transfer on SPEED+ and SHIRT despite appearing helpful on synthetic validation data. Similarly, standard multi-head self-attention treats all spatial keys equally regardless of local shadowing or specular blow-out. PRG-GDRNet resolves this by unifying three physics-aware inductive biases: analytic affine-illumination-invariant cues plus IN-normalized anisotropic strips (IISGR), heteroscedastic reliability estimation directly biasing attention key logits (HetRel + RG-PGSA), and differentiable 3D-to-2D perspective reprojection consistency (PhyReproj).

\section{Methodology}
\label{sec:method}

\subsection{Problem Formulation, Preprocessing, and Component Attribution}
\label{subsec:formulation}

Given a monocular RGB frame $\mathbf{I}\in\R^{3\times H_{\mathrm{img}}\times W_{\mathrm{img}}}$, calibrated pinhole camera intrinsics $\mathbf{K}\in\R^{3\times 3}$, and a known target spacecraft 3D CAD model $\M$, the objective is to recover the rigid transformation $\hat{\T}_{\mathrm{ego}} = [\hat{\mathbf{R}}_{\mathrm{ego}}\mid\hat{\mathbf{t}}_{\mathrm{ego}}] \in SE(3)$ mapping target body coordinates into the camera frame, together with a scalar zero-ground-truth GNC reliability confidence $c_{\mathrm{GNC}}\in[0,1]$.

\begin{figure*}[tbp]
    \centering
    \includegraphics[width=\textwidth]{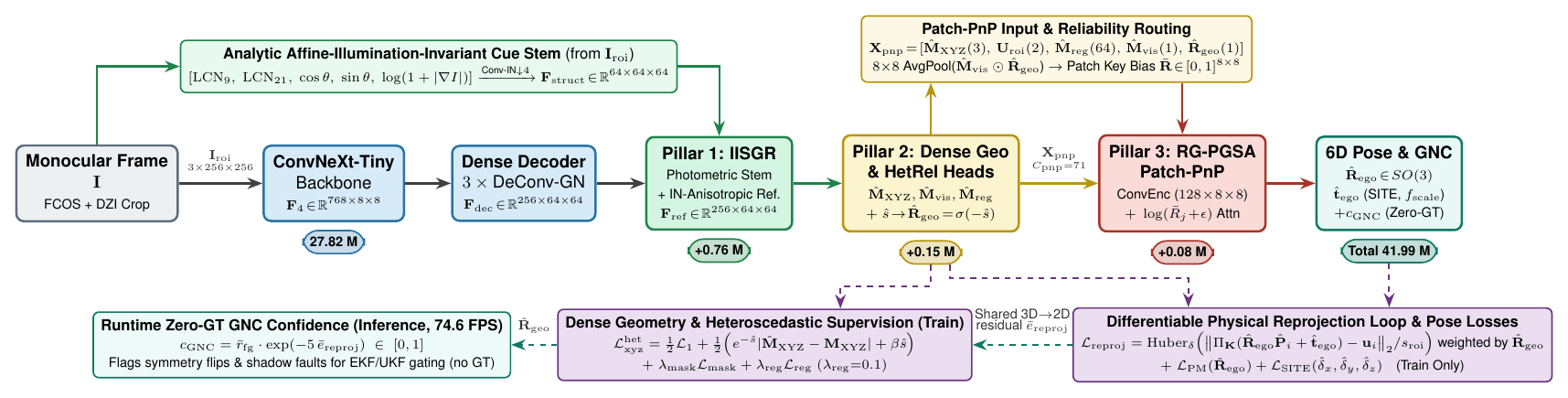}
    \caption{Overall architecture of \textbf{PRG-GDRNet}. Built on a ConvNeXt-Tiny dense geometry-guided backbone ($27.82\,\text{M}$), PRG-GDRNet integrates three lightweight physics- and reliability-guided pillars ($+0.99\,\text{M}$ total, $41.99\,\text{M}$ overall): Pillar 1 (IISGR, $+0.76\,\text{M}$) injects analytic affine-illumination-invariant cues and instance-normalized anisotropic refinement before dense prediction; Pillar 2 (HetRel, $+0.15\,\text{M}$) estimates calibrated dense geometric reliability $\hat{\mathbf{R}}_{\mathrm{geo}}$; Pillar 3 (RG-PGSA, $+0.08\,\text{M}$) injects log-reliability key bias into $8\times 8$ Patch-PnP self-attention. During training, a differentiable 3D-to-2D reprojection loop enforces closed-loop pose--geometry consistency at zero inference cost; at runtime ($74.6\,\text{FPS}$), the same reprojection residual and foreground reliability yield zero-GT GNC confidence $c_{\mathrm{GNC}}$.}
    \label{fig:architecture}
\end{figure*}

To prevent notational ambiguity across feature stages, attention heads, and geometric transforms, Table~\ref{tab:notation} summarizes all principal symbols and tensor dimensions used throughout this work. Furthermore, to ensure transparent scientific attribution, Table~\ref{tab:attribution} explicitly separates baseline components adapted from prior literature from the original mechanisms introduced by PRG-GDRNet.

\begin{table}[tbp]
    \centering
    \caption{Summary of key mathematical notation and tensor conventions.}
    \label{tab:notation}
    \scriptsize
    \setlength{\tabcolsep}{4pt}
    \begin{tabularx}{\linewidth}{@{}lX@{}}
        \toprule
        \textbf{Symbol} & \textbf{Definition and Dimensions} \\
        \midrule
        $\mathbf{I}_{\mathrm{roi}}$ & DZI-cropped RGB RoI input, $\mathbf{I}_{\mathrm{roi}}\in[0,1]^{3\times 256\times 256}$ \\
        $\mathbf{K},\,f_x,\,f_{\mathrm{ref}}$ & Camera intrinsic matrix $\in\R^{3\times 3}$, focal length, and reference focal length \\
        $(c_x^{\mathrm{roi}},c_y^{\mathrm{roi}}),\,s_{\mathrm{roi}}$ & Square DZI RoI center (px) and crop side length $s_{\mathrm{roi}}$ (px) \\
        $\mathbf{F}_{\mathrm{dec}},\,\mathbf{F}_{\mathrm{ref}}$ & Decoder and IISGR-refined feature maps $\in\R^{256\times 64\times 64}$ \\
        $\mathbf{F}_{\mathrm{struct}}$ & Photometric-invariant structural stem feature $\in\R^{64\times 64\times 64}$ \\
        $\hat{\mathbf{M}}_{\mathrm{XYZ}},\,\hat{\mathbf{M}}_{\mathrm{vis}},\,\hat{\mathbf{M}}_{\mathrm{reg}}$ & Predicted normalized 3D coords ($3\times 64\times 64$), visible mask ($1\times 64\times 64$), and $K_{\mathrm{reg}}{=}64$ surface region logits ($65\times 64\times 64$) \\
        $\hat{s},\,\hat{\mathbf{R}}_{\mathrm{geo}}$ & Clamped log-uncertainty $\hat{s}\in[-2.5,2.5]^{1\times 64\times 64}$ and reliability $\hat{\mathbf{R}}_{\mathrm{geo}}=\sigma(-\hat{s})$ \\
        $\mathbf{U}_{\mathrm{roi}},\,\mathbf{X}_{\mathrm{pnp}}$ & Normalized 2D RoI coordinate grid ($2\times 64\times 64$) and Patch-PnP input ($C_{\mathrm{pnp}}{=}71\times 64\times 64$) \\
        $\mathbf{Z}_0,\,\bar{\mathbf{R}}$ & Encoded $8\times 8$ patch tokens $\in\R^{64\times 128}$ and pooled patch reliability $\in[0,1]^{64}$ \\
        $G,\,N_h,\,d_h$ & IISGR groups ($G{=}8$), RG-PGSA heads ($N_h{=}4$), per-head dim ($d_h{=}128/N_h{=}32$) \\
        $\hat{\mathbf{R}}_{\mathrm{ego}},\,\hat{\mathbf{t}}_{\mathrm{ego}}$ & Predicted egocentric 3D rotation $\in SO(3)$ and metric translation $\in\R^3$ (m) \\
        $c_{\mathrm{GNC}}$ & Bounded runtime zero-GT GNC confidence score $\in[0,1]$ \\
        \bottomrule
    \end{tabularx}
\end{table}

\begin{table}[tbp]
    \centering
    \caption{Explicit attribution of adapted baseline components versus original contributions in PRG-GDRNet.}
    \label{tab:attribution}
    \scriptsize
    \setlength{\tabcolsep}{3.5pt}
    \begin{tabularx}{\linewidth}{@{}lllX@{}}
        \toprule
        \textbf{Stage} & \textbf{Component} & \textbf{Origin} & \textbf{Role / Adaptation Details} \\
        \midrule
        Det. & FCOS-R50-FPN & Adapted \cite{fcos} & Synthetic-only 2D target detector \\
        Crop & DZI + SITE + 6D Rot & Adapted \cite{gdrnet,rotation6d} & Focal-scaled $f_{\mathrm{scale}}{=}f_x/f_{\mathrm{ref}}$ for cross-camera transfer \\
        Backb. & ConvNeXt-Tiny + DeConv-GN & Adapted \cite{convnext,gdrnpp,groupnorm} & Shared baseline backbone ($27.82\,\text{M}$) and GN decoder \\
        Pillar 1 & \textbf{IISGR} ($+0.76\,\text{M}$) & \textbf{Original} & Analytic LCN+Sobel stem + IN anisotropic strips + cross-gate \\
        Pillar 2 & \textbf{HetRel} ($+0.15\,\text{M}$) & \textbf{Original} & Hybrid L1/Laplace-NLL calibrated reliability $\hat{\mathbf{R}}_{\mathrm{geo}}$ (adapt. \cite{kendall2017}) \\
        Pillar 3 & \textbf{RG-PGSA} ($+0.08\,\text{M}$) & \textbf{Original} & Multi-head Patch-PnP self-attn with learnable $\alpha_m\log(\bar{R}_j{+}\epsilon)$ bias \\
        Loop & \textbf{PhyReproj} & \textbf{Original} & Reliability-weighted 3D$\to$2D Huber training loop ($0$ test FLOPs) \\
        GNC & \textbf{Zero-GT $c_{\mathrm{GNC}}$} & \textbf{Original} & Runtime EKF/FDI confidence combining $\bar{r}_{\mathrm{fg}}$ and $\bar{e}_{\mathrm{reproj}}$ \\
        \bottomrule
    \end{tabularx}
\end{table}

\paragraph{Two-Stage Detection and Dynamic Zoom-In (DZI) Cropping}
In realistic autonomous operations, ground-truth bounding boxes are unavailable. Stage 1 runs a fully convolutional one-stage detector (FCOS-ResNet50-FPN \cite{fcos}) trained strictly on synthetic imagery with domain randomization to produce a 2D target box $(x_1, y_1, x_2, y_2)$ with width $b_w$, height $b_h$, and center $(c_x^0, c_y^0)$. Following the GDR-Net/GDRNPP DZI protocol \cite{gdrnet,gdrnpp}, during training the RoI center and square side length $s_{\mathrm{roi}}$ are randomly perturbed to simulate detector noise:
\begin{equation}
\begin{aligned}
    c_x^{\mathrm{roi}} &= c_x^0 + \eta_x b_w, \qquad c_y^{\mathrm{roi}} = c_y^0 + \eta_y b_h, \\
    s_{\mathrm{roi}} &= r_{\mathrm{pad}}\max(b_w, b_h)(1+\eta_s),
\end{aligned}
    \label{eq:dzi}
\end{equation}
where $r_{\mathrm{pad}}=1.5$ and $\eta_x, \eta_y, \eta_s \sim \mathcal{U}(-0.25, 0.25)$. At inference, DZI uses deterministic padding ($\eta_x=\eta_y=\eta_s=0$). The image is affine-warped into $\mathbf{I}_{\mathrm{roi}}\in[0,1]^{3\times 256\times 256}$, and all dense ground-truth supervision maps ($\mathbf{M}_{\mathrm{XYZ}}$, $\mathbf{M}_{\mathrm{vis}}$, $\mathbf{M}_{\mathrm{reg}}$) are aligned via the exact inverse affine transform onto the $64\times 64$ dense output grid.

\paragraph{Allocentric Rotation and Focal-Normalized SITE Translation}
To ensure visual-appearance consistency across off-axis spacecraft positions, Patch-PnP regresses a continuous 6D allocentric rotation vector $\hat{\mathbf{r}}_{6\mathrm{D}}=[\mathbf{a}_1,\mathbf{a}_2]\in\R^6$, orthonormalized via Gram--Schmidt into $\hat{\mathbf{R}}_{\mathrm{allo}}\in SO(3)$ \cite{rotation6d} and converted to egocentric rotation $\hat{\mathbf{R}}_{\mathrm{ego}} = \mathbf{R}_{\mathrm{ray}}^\top \hat{\mathbf{R}}_{\mathrm{allo}}$, where $\mathbf{R}_{\mathrm{ray}}$ is the minimum-angle rotation aligning the viewing ray $\hat{\mathbf{t}}_{\mathrm{ego}}/\|\hat{\mathbf{t}}_{\mathrm{ego}}\|_2$ to the optical axis $[0,0,1]^\top$. For metric translation recovery across cameras with differing focal lengths (such as SPEED+ at $f_x=2988.58\,\text{px}$ vs.\ SHIRT at $f_x=3020.01\,\text{px}$), we extend SITE \cite{cdpn,gdrnet} with explicit focal-ratio scaling $f_{\mathrm{scale}} = f_x / f_{\mathrm{ref}}$. Given predicted normalized offsets $(\hat{\delta}_x, \hat{\delta}_y)$ and scale-invariant depth $\hat{\delta}_z > 0$, the metric translation $\hat{\mathbf{t}}_{\mathrm{ego}}=[\hat{t}_x,\hat{t}_y,\hat{t}_z]^\top$ is decoded in closed form as:
\begin{equation}
\begin{aligned}
    \hat{t}_z &= \hat{\delta}_z \frac{S_{\mathrm{in}} f_{\mathrm{scale}}}{s_{\mathrm{roi}}}, \\
    \hat{t}_x &= \frac{(c_x^{\mathrm{roi}} + \hat{\delta}_x s_{\mathrm{roi}} - c_x)\,\hat{t}_z}{f_x}, \quad
    \hat{t}_y = \frac{(c_y^{\mathrm{roi}} + \hat{\delta}_y s_{\mathrm{roi}} - c_y)\,\hat{t}_z}{f_y},
\end{aligned}
    \label{eq:site}
\end{equation}
where $S_{\mathrm{in}}=256$ is the RoI input resolution and $(c_x,c_y)$ is the camera principal point. As illustrated in Fig.~\ref{fig:architecture}, a ConvNeXt-Tiny backbone extracts $\mathbf{F}_4\in\R^{768\times 8\times 8}$, which three transposed-convolution blocks with GroupNorm (32 groups) and GELU upsample to $\mathbf{F}_{\mathrm{dec}}\in\R^{256\times 64\times 64}$. PRG-GDRNet then executes its three coupled pillars.

\subsection{Pillar 1: Illumination-Invariant Structural Geometry Refinement (IISGR)}
\label{subsec:iisgr}

\begin{figure*}[tbp]
    \centering
    \includegraphics[width=\textwidth]{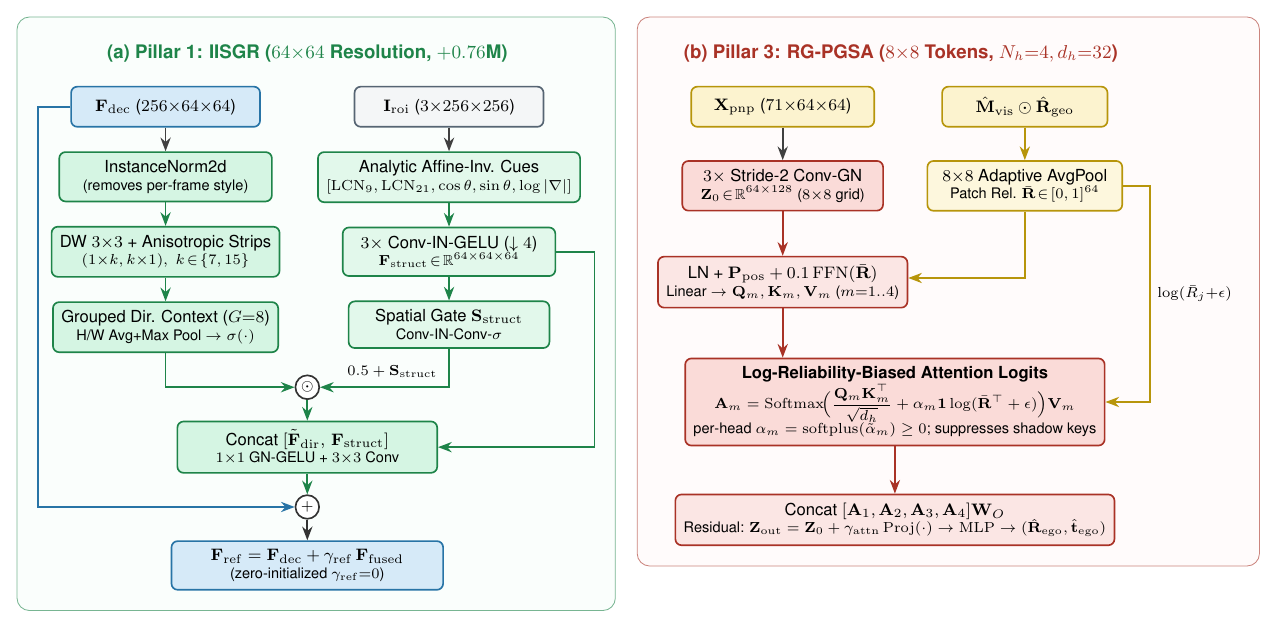}
    \caption{Detailed internal design of the two architectural pillars in PRG-GDRNet. \textbf{(a)} Pillar 1 (\textbf{IISGR}, $+0.76\,\text{M}$) combines an analytic 5-channel affine-illumination-invariant cue stem ($\LCN_9,\LCN_{21},g_{\cos},g_{\sin},g_{\mathrm{mag}}$) with instance-normalized anisotropic strip convolutions ($k\in\{7,15\}$) and grouped directional modulation ($G{=}8$), fused via cross-domain spatial gating and a zero-initialized residual $\gamma_{\mathrm{ref}}$. \textbf{(b)} Pillar 3 (\textbf{RG-PGSA}, $+0.08\,\text{M}$) pools the pixel-wise reliability product $\hat{\mathbf{M}}_{\mathrm{vis}}\odot\hat{\mathbf{R}}_{\mathrm{geo}}$ to $8\times 8$ patch anchors $\bar{\mathbf{R}}$ and adds per-head learnable log-reliability key biases $\alpha_m\log(\bar{R}_j+\epsilon)$ to attention logits so that shadowed or specular tokens are suppressed during global geometric consensus.}
    \label{fig:modules}
\end{figure*}

Spacecraft images across synthetic renderers and physical TRON optical chambers exhibit strong global and local photometric shifts—gain/exposure differences, sensor noise floors, diffuse albedo bounce, and harsh directional shadows—that distort standard convolutional activations. Simultaneously, spacecraft hulls combine flat, textureless buses with thin, high-aspect-ratio booms, antennae, and solar panels whose 2D projections span elongated horizontal or vertical extents. IISGR addresses both challenges at the $64\times 64$ decoder resolution via two parallel branches (Fig.~\ref{fig:modules}a).

\paragraph{Analytic Affine-Illumination-Invariant Cue Stem}
Operating directly on the $256\times 256$ RoI luminance $L = \frac{1}{3}(R+G+B)$, we compute five analytic, parameter-free structural channels designed to remain invariant under arbitrary positive affine photometric transformations $L' = aL + b$ ($a>0$):
\begin{align}
    \LCN_k(L) &= \tanh\!\left(0.5\,\frac{L - \mu_k(L)}{\sqrt{\sigma_k^2(L) + \varepsilon_{\mathrm{lcn}}}}\right), \quad k \in \{9, 21\}, \label{eq:lcn}\\
    g_{\cos} &= \frac{g_x}{m}\,w_e, \quad g_{\sin} = \frac{g_y}{m}\,w_e, \quad w_e = \frac{m}{m + 0.02}, \label{eq:grad_ori}\\
    g_{\mathrm{mag}} &= \tanh\!\left(0.5\,\frac{\log(1 + 20m) - \mu_{\log}}{\max(\sigma_{\log}, 10^{-4})}\right), \label{eq:grad_mag}
\end{align}
where $\mu_k$ and $\sigma_k^2$ denote local box mean and variance over $k\times k$ windows ($\varepsilon_{\mathrm{lcn}}=10^{-3}$), $(g_x, g_y)$ are Sobel spatial derivatives with magnitude $m = \sqrt{g_x^2 + g_y^2 + 10^{-6}}$, and $(\mu_{\log}, \sigma_{\log})$ are per-RoI spatial mean and standard deviation of $\log(1+20m)$. Under $L' = aL + b$, both the local contrast ratios $\LCN_9, \LCN_{21}$ (in the high-contrast limit $\sigma_k^2 \gg \varepsilon_{\mathrm{lcn}}$) and the unit gradient orientations $(g_{\cos}, g_{\sin})$ cancel $a$ and $b$ identically, while the soft edge gate $w_e$ suppresses random sensor noise on flat dark-space backgrounds. Stacking $\mathbf{C}_{\mathrm{phy}} = [\LCN_9, \LCN_{21}, g_{\cos}, g_{\sin}, g_{\mathrm{mag}}] \in \R^{5\times 256\times 256}$, a three-layer Conv--IN--GELU encoder (strides $2, 2, 1$) maps these cues to $\mathbf{F}_{\mathrm{struct}} \in \R^{64\times 64\times 64}$.

\paragraph{Instance-Normalized Anisotropic Directional Refinement}
In parallel, the decoder feature $\mathbf{F}_{\mathrm{dec}}\in\R^{256\times 64\times 64}$ first passes through affine $\mathrm{InstanceNorm2d}$ to strip per-image radiometric style bias ($\mathbf{F}_{\mathrm{in}} = \IN(\mathbf{F}_{\mathrm{dec}})$). To capture both compact spacecraft hull corners and elongated booms or solar arrays without quadratic parameter growth, $\mathbf{F}_{\mathrm{in}}$ is processed by a depthwise $3\times 3$ branch in parallel with multi-scale separable anisotropic strip convolutions:
\begin{equation}
    \mathbf{F}_{\mathrm{aniso}} = \mathrm{DW}_{3\times 3}(\mathbf{F}_{\mathrm{in}}) + \sum_{k \in \{7, 15\}} \mathrm{DW}_{k\times 1}\!\left(\mathrm{DW}_{1\times k}(\mathbf{F}_{\mathrm{in}})\right).
    \label{eq:strips}
\end{equation}
The kernel spans $k\in\{7,15\}$ on the $64\times 64$ grid correspond to $11\%$ and $23\%$ of the RoI width, matching the characteristic aspect ratios of solar-panel struts and spacecraft edge ribs while keeping depthwise cost negligible. Next, channels are partitioned into $G=8$ groups ($\mathbf{F}_{\mathrm{aniso}}^{(g)}\in\R^{32\times 64\times 64}$); each group aggregates horizontal and vertical directional profiles via combined average and maximum pooling along height and width, passes through a shared $1\times 1$ bottleneck with GroupNorm and GELU (reduction ratio $r=4$), and applies sigmoid directional modulation to produce $\mathbf{F}_{\mathrm{dir}}$.

Finally, $\mathbf{F}_{\mathrm{struct}}$ generates a cross-domain spatial reliability gate $\mathbf{S}_{\mathrm{struct}} = \sigma(\mathrm{Conv}_{1\times 1}(\mathrm{GELU}(\IN(\mathrm{Conv}_{3\times 3}(\mathbf{F}_{\mathrm{struct}})))))\in(0,1)^{1\times 64\times 64}$ that modulates $\mathbf{F}_{\mathrm{dir}}$ via $(0.5 + \mathbf{S}_{\mathrm{struct}})$ before channel concatenation and $1\times 1$ GN--GELU + $3\times 3$ Conv fusion:
\begin{equation}
\begin{aligned}
    \tilde{\mathbf{F}}_{\mathrm{dir}} &= \mathbf{F}_{\mathrm{dir}} \odot (0.5 + \mathbf{S}_{\mathrm{struct}}), \\
    \mathbf{F}_{\mathrm{ref}} &= \mathbf{F}_{\mathrm{dec}} + \gamma_{\mathrm{ref}}\,\mathcal{F}_{\mathrm{fuse}}\!\left(\Concat[\tilde{\mathbf{F}}_{\mathrm{dir}},\,\mathbf{F}_{\mathrm{struct}}]\right),
\end{aligned}
    \label{eq:iisgr_out}
\end{equation}
where $\gamma_{\mathrm{ref}}$ is a learnable scalar initialized at $0$ so that IISGR begins as an exact identity mapping and introduces structural refinement smoothly during training.

\subsection{Pillar 2: Heteroscedastic Reliability and Reliability-Gated Patch Self-Attention (HetRel + RG-PGSA)}
\label{subsec:hetrel_rgpgsa}

From $\mathbf{F}_{\mathrm{ref}}$, a shared $1\times 1$ dense prediction head outputs the visible spacecraft mask logits $\hat{\mathbf{M}}_{\mathrm{vis}}^{\mathrm{logit}}\in\R^{1\times 64\times 64}$ ($\hat{\mathbf{M}}_{\mathrm{vis}}=\sigma(\hat{\mathbf{M}}_{\mathrm{vis}}^{\mathrm{logit}})$), normalized 3D object coordinates $\hat{\mathbf{M}}_{\mathrm{XYZ}}\in\R^{3\times 64\times 64}$, and $K_{\mathrm{reg}}+1$ surface region logits $\hat{\mathbf{M}}_{\mathrm{reg}}^{\mathrm{logit}}\in\R^{65\times 64\times 64}$ obtained via farthest-point surface partitioning ($K_{\mathrm{reg}}=64$ foreground regions plus background).

\paragraph{Self-Calibrated Heteroscedastic Geometric Reliability (HetRel)}
Under deep shadows, severe motion blur, or saturated MLI specular glare, dense 3D coordinates cannot be inferred with uniform precision across the spacecraft silhouette. We attach a compact 2-layer head ($3\times 3$ Conv--GN--GELU to 64 channels followed by $1\times 1$ Conv, $+0.15\,\text{M}$ parameters) to predict a pixel-wise log-uncertainty map clamped for numerical stability:
\begin{equation}
\begin{aligned}
    \hat{s} &= \clip\!\left(\mathcal{H}_{\mathrm{rel}}(\mathbf{F}_{\mathrm{ref}}),\;-2.5,\;2.5\right), \\
    \hat{\mathbf{R}}_{\mathrm{geo}} &= \sigma(-\hat{s}) \in [0.076,\,0.924].
\end{aligned}
    \label{eq:hetrel}
\end{equation}
The final layer is zero-weighted with bias $-1.0$ so that training starts optimistically at $\hat{\mathbf{R}}_{\mathrm{geo}}\approx 0.731$. Rather than requiring ground-truth uncertainty annotations, $\hat{s}$ is learned end-to-end via a hybrid dense coordinate objective combining standard $\ell_1$ regression with heteroscedastic Laplace negative log-likelihood \cite{kendall2017} over visible foreground pixels $\Omega_v$:
\begin{equation}
    \mathcal{L}_{\mathrm{xyz}} = \frac{1}{2}\mathcal{L}_{1,\mathrm{xyz}} + \frac{1}{2|\Omega_v|} \sum_{p\in\Omega_v} \left(e^{-\hat{s}_p}\,\bar{e}_{\mathrm{xyz}}(p) + \beta \hat{s}_p\right),
    \label{eq:loss_het}
\end{equation}
where $\bar{e}_{\mathrm{xyz}}(p) = \frac{1}{3}\|\hat{\mathbf{M}}_{\mathrm{XYZ}}(p) - \mathbf{M}_{\mathrm{XYZ}}(p)\|_1$ and $\beta = 0.15$ balances attenuation against trivial uncertainty inflation. Differentiating Eq.~\eqref{eq:loss_het} with respect to $\hat{s}_p$ yields the exact closed-form stationary point $\hat{s}_p^* = \log(\bar{e}_{\mathrm{xyz}}(p)/\beta)$, ensuring that $\hat{\mathbf{R}}_{\mathrm{geo}}(p)=\sigma(-\hat{s}_p)$ decreases monotonically wherever local 3D coordinate error is intrinsically irreducible (e.g., saturated glare or shadow voids), while the $0.5\,\mathcal{L}_{1,\mathrm{xyz}}$ anchor prevents coordinate under-supervision.

\paragraph{Reliability-Gated Patch Geometric Self-Attention (RG-PGSA)}
Following GDR-Net, dense geometric predictions are concatenated with normalized 2D RoI coordinates $\mathbf{U}_{\mathrm{roi}}\in[-1,1]^{2\times 64\times 64}$ and—distinctively in PRG-GDRNet—the reliability map $\hat{\mathbf{R}}_{\mathrm{geo}}$, forming $\mathbf{X}_{\mathrm{pnp}} = [\hat{\mathbf{M}}_{\mathrm{XYZ}}(3), \mathbf{U}_{\mathrm{roi}}(2), \hat{\mathbf{M}}_{\mathrm{reg}}(64), \hat{\mathbf{M}}_{\mathrm{vis}}(1), \hat{\mathbf{R}}_{\mathrm{geo}}(1)] \in \R^{71\times 64\times 64}$. Three stride-2 Conv--GN--GELU layers compress $\mathbf{X}_{\mathrm{pnp}}$ into $N=64$ spatial tokens on an $8\times 8$ grid, $\mathbf{Z}_0\in\R^{64\times 128}$.

Standard patch self-attention allows corrupted dark-shadow tokens to pollute global consensus across the $8\times 8$ grid. In RG-PGSA (Fig.~\ref{fig:modules}b), we first pool the effective foreground reliability to the $8\times 8$ token grid, $\bar{\mathbf{R}} = \AvgPool_{8\times 8}(\hat{\mathbf{M}}_{\mathrm{vis}}\odot\hat{\mathbf{R}}_{\mathrm{geo}})\in[0,1]^{64}$. After LayerNorm, learnable 2D positional embeddings $\mathbf{P}_{\mathrm{pos}}$, and a small reliability embedding $0.1\,\mathrm{FFN}(\bar{\mathbf{R}})$ are added before projecting into $N_h=4$ heads ($d_h = 128/N_h = 32$) of queries, keys, and values $(\mathbf{Q}_m,\mathbf{K}_m,\mathbf{V}_m)$. Crucially, each head $m\in\{1,\dots,N_h\}$ injects a non-negative learnable log-reliability key bias directly into the attention logits:
\begin{equation}
    \mathbf{A}_m = \Softmax\!\left(\frac{\mathbf{Q}_m \mathbf{K}_m^\top}{\sqrt{d_h}} + \alpha_m \mathbf{1}_{64}\,\log(\max(\bar{\mathbf{R}}^\top, \epsilon))\right)\mathbf{V}_m,
    \label{eq:rg_pgsa}
\end{equation}
where $\alpha_m = \softplus(\tilde{\alpha}_m) \ge 0$ (initialized to $\alpha_m\approx 1.0$) and $\epsilon = 10^{-3}$. Notice the physical behavior of Eq.~\eqref{eq:rg_pgsa}: when patch $j$ lies in deep shadow or glare ($\bar{R}_j \to 0$), $\log(\max(\bar{R}_j,\epsilon)) \to -6.91$, multiplicatively suppressing key $j$'s post-softmax weight by $(\bar{R}_j+\epsilon)^{\alpha_m}$ so that all queries naturally route attention toward crisp, sunlit structural anchors. Concatenated heads pass through an output projection and zero-initialized residual $\mathbf{Z}_{\mathrm{out}} = \mathbf{Z}_0 + \gamma_{\mathrm{attn}}\,\mathrm{Proj}([\mathbf{A}_1,\dots,\mathbf{A}_{N_h}])$ before a lightweight MLP regresses $(\hat{\mathbf{r}}_{6\mathrm{D}}, \hat{\mathbf{t}}_{\mathrm{SITE}})$. The entire RG-PGSA module adds only $0.08\,\text{M}$ parameters.

\subsection{Pillar 3: Differentiable Physical Reprojection Loop and Zero-GT GNC Confidence}
\label{subsec:phyreproj}

In standard GDR-Net/GDRNPP, the dense coordinate head and the Patch-PnP head receive separate ground-truth losses, allowing subtle inconsistencies between predicted 3D surface coordinates $\hat{\mathbf{M}}_{\mathrm{XYZ}}$ and the regressed pose $(\hat{\mathbf{R}}_{\mathrm{ego}}, \hat{\mathbf{t}}_{\mathrm{ego}})$ to persist under domain shift. PRG-GDRNet closes this loop via differentiable perspective camera geometry.

For every pixel $i$ on the $64\times 64$ grid with known full-image 2D pixel coordinate $\mathbf{u}_i\in\R^2$, the predicted normalized coordinate is denormalized into metric spacecraft body coordinates $\hat{\mathbf{P}}_i = \mathbf{b}_{\min} + \mathbf{e} \odot \hat{\mathbf{M}}_{\mathrm{XYZ}}(i)$ using the CAD bounding-box origin $\mathbf{b}_{\min}$ and extents $\mathbf{e}$, transformed into the camera frame via the network's own predicted pose, and projected through the calibrated pinhole operator $\Pi_{\mathbf{K}}$:
\begin{equation}
    e_{\mathrm{reproj}}(i) = \frac{1}{s_{\mathrm{roi}}}\left\|\Pi_{\mathbf{K}}\!\left(\hat{\mathbf{R}}_{\mathrm{ego}}\hat{\mathbf{P}}_i + \hat{\mathbf{t}}_{\mathrm{ego}}\right) - \mathbf{u}_i\right\|_2,
    \label{eq:reproj_res}
\end{equation}
where normalization by the RoI side length $s_{\mathrm{roi}}$ renders residuals dimensionless and scale-invariant across ranges from $1\,\text{m}$ to $10\,\text{m}$. During training, we impose a reliability-weighted Huber reprojection self-consistency loss over visible foreground pixels:
\begin{equation}
    \mathcal{L}_{\mathrm{reproj}} = \frac{\sum_{i\in\Omega_v} \mathrm{sg}\!\left(\hat{\mathbf{R}}_{\mathrm{geo}}(i)\right)\,\Huber_\delta\!\left(e_{\mathrm{reproj}}(i)\right)}{\max\!\left(\sum_{i\in\Omega_v}\mathrm{sg}(\hat{\mathbf{R}}_{\mathrm{geo}}(i)),\;1\right)},
    \label{eq:loss_reproj}
\end{equation}
with $\delta = 0.1$ \cite{huber1964} and stop-gradient $\mathrm{sg}(\cdot)$ preventing trivial reliability collapse. Because $\mathcal{L}_{\mathrm{reproj}}$ couples gradients between the dense geometry head and Patch-PnP strictly during training, it adds \emph{zero parameters and zero FLOPs} at inference. To prevent noisy early-epoch pose estimates from destabilizing dense coordinate learning, its weight ramps linearly from $0$ to $\lambda_{\mathrm{reproj}}=0.5$ over the first 3 epochs.

\paragraph{Complete Multi-Task Training Objective}
Combining all terms yields:
\begin{align}
    \mathcal{L}_{\mathrm{total}} &= \lambda_{\mathrm{xyz}}\mathcal{L}_{\mathrm{xyz}} + \lambda_{\mathrm{mask}}\mathcal{L}_{\mathrm{mask}} + \lambda_{\mathrm{reg}}\mathcal{L}_{\mathrm{reg}} \nonumber\\
    &\quad + \lambda_{\mathrm{PM}}\mathcal{L}_{\mathrm{PM}} + \lambda_{\mathrm{cent}}\mathcal{L}_{\mathrm{cent}} + \lambda_{z}\mathcal{L}_{z} + \lambda_{\mathrm{reproj}}(t)\mathcal{L}_{\mathrm{reproj}},
    \label{eq:loss_total}
\end{align}
where $\mathcal{L}_{\mathrm{mask}}$ is binary cross-entropy on $\hat{\mathbf{M}}_{\mathrm{vis}}^{\mathrm{logit}}$, $\mathcal{L}_{\mathrm{reg}}$ is foreground cross-entropy on $\hat{\mathbf{M}}_{\mathrm{reg}}^{\mathrm{logit}}$, $\mathcal{L}_{\mathrm{PM}}$ is the extent-normalized point-matching rotation loss over 512 randomly subsampled CAD surface points \cite{gdrnet}, and $\mathcal{L}_{\mathrm{cent}}, \mathcal{L}_z$ are $\ell_1$ losses on SITE centroid and depth targets. Default loss weights are $(\lambda_{\mathrm{xyz}},\lambda_{\mathrm{mask}},\lambda_{\mathrm{reg}},\lambda_{\mathrm{PM}},\lambda_{\mathrm{cent}},\lambda_z,\lambda_{\mathrm{reproj}}) = (1.0, 1.0, 0.1, 1.0, 1.0, 1.0, 0.5)$.

\paragraph{Runtime Zero-GT GNC Confidence Score}
A key operational requirement for closed-loop spaceborne GNC \cite{ast_brandonisio2024,ast_dixon2025} is detecting single-frame pose failures—especially near-$180^\circ$ symmetry flips or heavy shadow corruptions—\emph{without} ground-truth pose. Because PRG-GDRNet outputs both calibrated pixel reliability $\hat{\mathbf{R}}_{\mathrm{geo}}$ and dense 3D coordinates $\hat{\mathbf{M}}_{\mathrm{XYZ}}$ alongside $(\hat{\mathbf{R}}_{\mathrm{ego}},\hat{\mathbf{t}}_{\mathrm{ego}})$, we reuse Eq.~\eqref{eq:reproj_res} directly at test time over predicted foreground pixels ($\hat{\mathbf{M}}_{\mathrm{vis}} > 0.5$) to define a closed-form, zero-GT GNC confidence score:
\begin{equation}
    c_{\mathrm{GNC}} = \bar{r}_{\mathrm{fg}} \cdot \exp\!\left(-5\,\bar{e}_{\mathrm{reproj}}\right) \in [0, 1],
    \label{eq:c_gnc}
\end{equation}
where $\bar{r}_{\mathrm{fg}}$ is the foreground-averaged reliability and $\bar{e}_{\mathrm{reproj}}$ is the reliability-weighted mean foreground reprojection residual from Eq.~\eqref{eq:reproj_res}. When Patch-PnP undergoes a symmetry flip or translation collapse, the predicted pose contradicts the dense surface geometry, driving $\bar{e}_{\mathrm{reproj}}$ sharply upward and collapsing $c_{\mathrm{GNC}}$; conversely, when severe darkness corrupts dense coordinates globally, $\bar{r}_{\mathrm{fg}}$ drops directly. Computing Eq.~\eqref{eq:c_gnc} requires $<0.15\,\text{ms}$ per frame and provides an immediate gating trigger for downstream Extended or Unscented Kalman Filters (EKF/UKF).

\section{Experimental Setup and Results}
\label{sec:experiments}

\subsection{Spacecraft Benchmarks, Sensor Parameters, and Orbital Stress Suite}
\label{subsec:datasets}

To evaluate genuine sim-to-real transfer rather than synthetic-only accuracy, we drop non-spacecraft terrestrial benchmarks and conduct all experiments exclusively on three aerospace benchmarks spanning real robotic HIL testbeds, continuous rendezvous trajectories, physically based orbital stress scenarios, and physical laboratory mockup photographs (Fig.~\ref{fig:benchmarks} and Table~\ref{tab:datasets}):

\begin{figure*}[tbp]
    \centering
    \includegraphics[width=\textwidth]{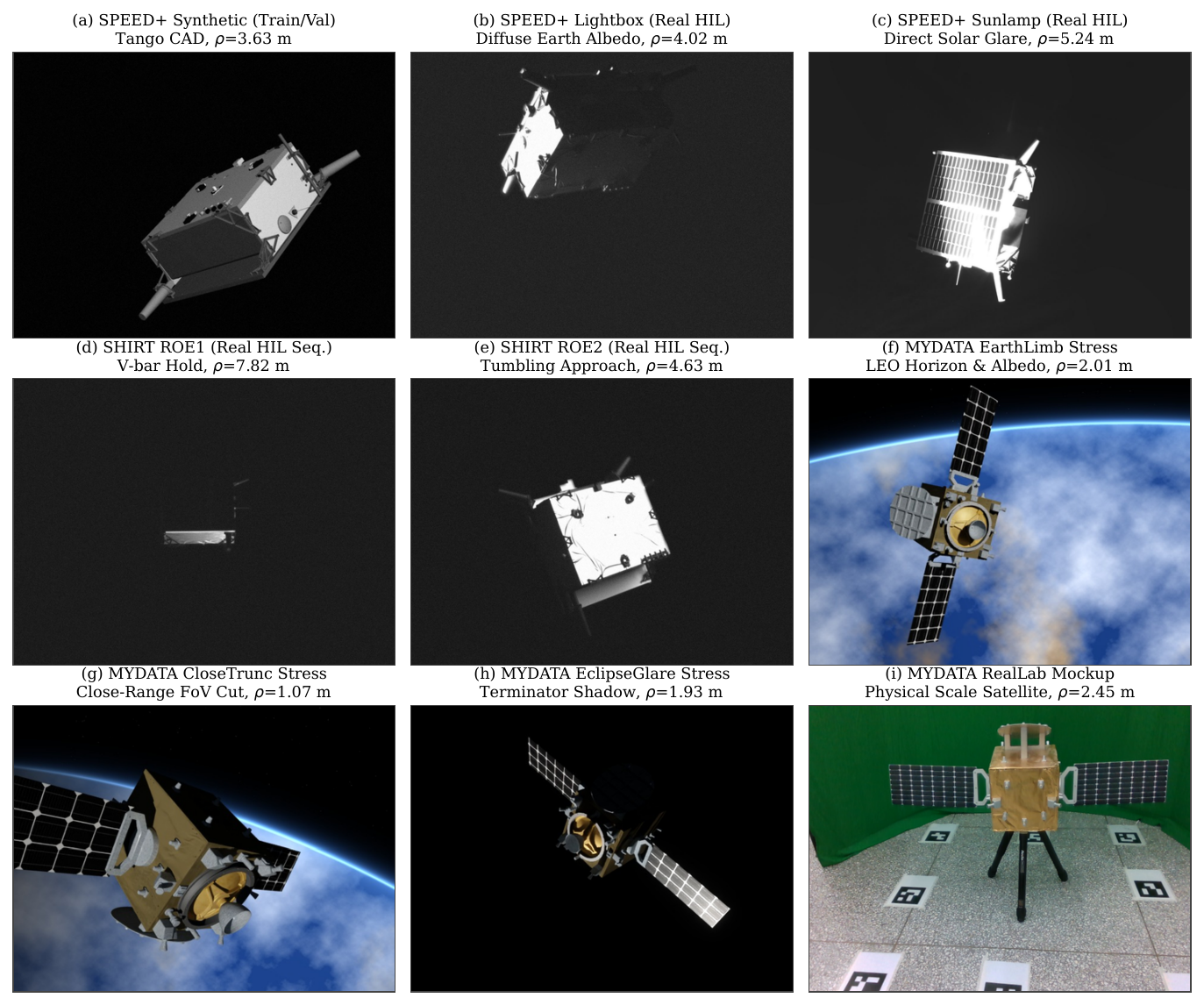}
    \caption{Representative imagery across all three aerospace evaluation suites used in this study. \textbf{Top row:} SPEED+ v2 \cite{speedplus} (\texttt{synthetic} training domain vs.\ physical HIL \texttt{lightbox} Earth-albedo and \texttt{sunlamp} direct-solar testbeds). \textbf{Middle row:} SHIRT v1 \cite{shirt} continuous HIL rendezvous trajectories (\texttt{ROE1} far-range circumnavigation at $7.2$--$8.1\,\text{m}$ and \texttt{ROE2} approach-and-recede at $2.9$--$7.9\,\text{m}$) plus \texttt{MYDATA-EarthLimb}. \textbf{Bottom row:} Upgraded \texttt{MYDATA-OrbitalStress} physically based BlenderProc2 OPTIX scenarios (\texttt{CloseTrunc}, \texttt{EclipseGlare}) and zero-shot physical laboratory mockup photographs (\texttt{MYDATA-RealLab}).}
    \label{fig:benchmarks}
\end{figure*}

\begin{table*}[tbp]
    \centering
    \caption{Complete spacecraft benchmark, 3D CAD geometry, camera intrinsic, and range specifications.}
    \label{tab:datasets}
    \scriptsize
    \setlength{\tabcolsep}{3.5pt}
    \resizebox{\textwidth}{!}{%
    \begin{tabular}{@{}llllclcc@{}}
        \toprule
        \textbf{Benchmark / Split} & \textbf{Optical Domain} & \textbf{Role} & \textbf{Target CAD (Extents, $d$)} & \textbf{Resolution} & \textbf{Camera Intrinsics $(f_x,f_y,c_x,c_y)$} & \textbf{Frames} & \textbf{Range [min, max] (mean)} \\
        \midrule
        SPEED+ \texttt{syn\_train} \cite{speedplus} & OpenGL Synthetic & Train & Tango ($1.11{\times}1.09{\times}0.34\,\text{m}$, $1.381\,\text{m}$) & $1920{\times}1200$ & $(2988.58, 2988.34, 960.0, 600.0)$ & 47,966 & $[2.25, 10.00]\,\text{m}$ ($6.13\,\text{m}$) \\
        SPEED+ \texttt{syn\_val} & OpenGL Synthetic & Val & Tango ($d=1.381\,\text{m}$) & $1920{\times}1200$ & $(2988.58, 2988.34, 960.0, 600.0)$ & 11,994 & $[2.25, 10.00]\,\text{m}$ ($6.14\,\text{m}$) \\
        SPEED+ \texttt{lightbox} & \textbf{Real HIL (TRON)} & Zero-Shot Test & Tango Half-Scale Mockup & $1920{\times}1200$ & $(2988.58, 2988.34, 960.0, 600.0)$ & 6,740 & $[2.47, 9.55]\,\text{m}$ ($6.03\,\text{m}$) \\
        SPEED+ \texttt{sunlamp} & \textbf{Real HIL (TRON)} & Zero-Shot Test & Tango Half-Scale Mockup & $1920{\times}1200$ & $(2988.58, 2988.34, 960.0, 600.0)$ & 2,791 & $[2.48, 9.55]\,\text{m}$ ($6.01\,\text{m}$) \\
        \midrule
        SHIRT \texttt{roe1\_lb} \cite{shirt} & \textbf{Real HIL Seq.} & Zero-Shot Test & Tango (Cross-Camera) & $1920{\times}1200$ & $(3020.01, 3020.01, 960.0, 600.0)$ & 2,371 & $[7.17, 8.05]\,\text{m}$ ($7.61\,\text{m}$) \\
        SHIRT \texttt{roe2\_lb} \cite{shirt} & \textbf{Real HIL Seq.} & Zero-Shot Test & Tango (Cross-Camera) & $1920{\times}1200$ & $(3020.01, 3020.01, 960.0, 600.0)$ & 2,371 & $[2.89, 7.87]\,\text{m}$ ($5.27\,\text{m}$) \\
        \midrule
        MYDATA \texttt{syn\_train} & Blender Synthetic & Train & Sat-M ($1.37{\times}0.50{\times}0.53\,\text{m}$, $1.551\,\text{m}$) & $640{\times}480$ & $(601.95, 601.94, 327.58, 247.23)$ & 54,075 & $[1.26, 4.24]\,\text{m}$ ($2.24\,\text{m}$) \\
        MYDATA \texttt{syn\_val} & Held-Out Scenes (4) & Val & Sat-M ($d=1.551\,\text{m}$) & $640{\times}480$ & $(601.95, 601.94, 327.58, 247.23)$ & 4,000 & $[1.22, 4.21]\,\text{m}$ ($2.25\,\text{m}$) \\
        MYDATA \texttt{DeepSpace} & Clean Orbital Test & Test & Sat-M ($d=1.551\,\text{m}$) & $640{\times}480$ & $(601.95, 601.94, 327.58, 247.23)$ & 1,275 & $[1.46, 3.04]\,\text{m}$ ($2.27\,\text{m}$) \\
        MYDATA \texttt{OrbitalOcc} & Horizon / Occluded & Test & Sat-M ($d=1.551\,\text{m}$) & $640{\times}480$ & $(601.95, 601.94, 327.58, 247.23)$ & 4,025 & $[1.45, 3.05]\,\text{m}$ ($2.15\,\text{m}$) \\
        MYDATA \texttt{OrbitalStress} & \textbf{BlenderProc2 OPTIX} & Stress Test & Sat-M (3 Orbital Hazards) & $640{\times}480$ & $(601.95, 601.94, 327.58, 247.23)$ & 1,495 & $[0.95, 3.25]\,\text{m}$ ($2.05\,\text{m}$) \\
        MYDATA \texttt{RealLab} & \textbf{Real Lab Camera} & Zero-Shot Test & Physical Scale Mockup & $640{\times}480$ & $(607.26, 607.47, 318.85, 248.98)$ & 295 & $[1.97, 3.42]\,\text{m}$ ($2.54\,\text{m}$) \\
        \bottomrule
    \end{tabular}}
\end{table*}

\begin{enumerate}
    \item \textbf{SPEED+ v2 \cite{speedplus,spec2021}:} Uses the 11,330-vertex Tango CAD mesh ($d=1.381\,\text{m}$). We generate dense pixel-wise 3D coordinate maps, visible masks, and 64-region partitions strictly for the 47,966 \texttt{synthetic} training frames via exact OpenGL/CPU rasterization verified to $<0.4\,\text{px}$ reprojection accuracy. Zero images from \texttt{lightbox} (6,740 real TRON Earth-albedo frames) or \texttt{sunlamp} (2,791 real TRON harsh solar-lamp frames) are ever seen during training or hyperparameter tuning.
    \item \textbf{SHIRT v1 \cite{shirt}:} Evaluates zero-shot transfer of the exact SPEED+-trained weights onto two continuous 2,371-frame HIL rendezvous sequences (\texttt{roe1\_lb} far-range orbit at $7.17$--$8.05\,\text{m}$; \texttt{roe2\_lb} dynamic approach from $7.87\,\text{m}$ down to $2.89\,\text{m}$) captured with a subtly recalibrated camera ($f_x=3020.01\,\text{px}$, $f_{\mathrm{scale}}=1.0105$).
    \item \textbf{Upgraded MYDATA Spacecraft Benchmark:} Features a 697,664-vertex asymmetric multi-appendage satellite model (\texttt{Sat-M}, $d=1.551\,\text{m}$). Training uses 54,075 synthetic frames across 55 scenes, with 4 held-out scenes (4,000 frames) for validation. To eliminate unrealistic terrestrial clutter and floating asteroid artifacts present in legacy synthetic tests, we retain clean orbital splits (\texttt{DeepSpace}, 1,275 frames; \texttt{OrbitalOcc}, 4,025 frames) and render a dedicated 1,495-frame physically based \textbf{MYDATA-OrbitalStress} test suite using BlenderProc2 OPTIX ray tracing \cite{blenderproc2} comprising three realistic orbital failure regimes: (i) \texttt{EarthLimb} (500 frames over bright curved planetary horizons with atmospheric albedo backscatter), (ii) \texttt{CloseTrunc} (495 close-approach frames at $0.95$--$1.6\,\text{m}$ where $15\%$--$55\%$ of the spacecraft exits the camera frustum), and (iii) \texttt{EclipseGlare} (500 grazing solar-terminator frames at $75^\circ$--$122^\circ$ phase angles with high-contrast self-shadowing and optical lens bloom). In addition, we evaluate zero-shot transfer on 295 real laboratory mockup photographs (\texttt{MYDATA-RealLab}, scene \texttt{000011}). A geometric projection audit of all 697,664 CAD vertices onto \texttt{MYDATA-RealLab} confirmed that the physical lab mockup images at $\approx 1.25\times$ the nominal CAD scale relative to its annotated translation vectors, inducing an unavoidable $\approx 0.63\,\text{m}$ systematic depth offset across \emph{all} CAD-calibrated models; we therefore report scale-invariant rotation error $E_R$ transparently as the primary metric on \texttt{MYDATA-RealLab}.
\end{enumerate}

\subsection{Implementation Details, Real 2D Detector, and Evaluation Metrics}
\label{subsec:impl}

\paragraph{Controlled Training Protocol}
All pose models are implemented in PyTorch \cite{pytorch} and trained identically under distributed data parallelism (2$\times$ NVIDIA RTX 4090 GPUs, global batch size 192, AdamW \cite{adamw}, weight decay $0.05$, base learning rate $3\times 10^{-4}$ with $2\times$ head multiplier, 2-epoch linear warmup + cosine decay). SPEED+ models train for 40 epochs; MYDATA models train for 30 epochs. To guarantee rigorous fairness, \emph{every} baseline and proposed variant shares identical data loaders, random DZI cropping, radiometric space augmentations (gamma $[0.5, 2.0]$, affine contrast/brightness, directional shadow gradients, Gaussian/Poisson sensor noise, random specular flares), and domain-randomized style augmentation \cite{jackson2019styleaug} (plus a dedicated \emph{No-Style-Aug} ablation control verifying architectural gains without style augmentation). For statistical rigor, both the primary baseline (\texttt{GDRNPP}) and \texttt{PRG-GDRNet} are trained across three independent random seeds ($\{42, 1024, 2026\}$), reporting mean $\pm$ standard deviation and paired Wilcoxon signed-rank $p$-values across all test frames.

\paragraph{Real Stage-1 2D Spacecraft Detector}
To answer end-to-end operational feasibility without ground-truth bounding boxes, we train an anchor-free FCOS-ResNet50-FPN detector \cite{fcos} strictly on synthetic training frames for each benchmark (SPEED+ and MYDATA, using procedural background and radiometric randomization). Table~\ref{tab:detector} summarizes detector accuracy and latency: FCOS achieves a $100\%$ detection rate across every real HIL and orbital stress split, with $21.51\,\text{ms}$ ($46.5\,\text{FPS}$) latency on $1920\times 1200$ SPEED+/SHIRT frames and $23.13\,\text{ms}$ ($43.2\,\text{FPS}$) on $640\times 480$ MYDATA frames, including zero-shot $90.51\%$ Recall@IoU0.5 on physical \texttt{MYDATA-RealLab} photographs.

\begin{table}[tbp]
    \centering
    \caption{Stage-1 synthetic-trained FCOS-ResNet50-FPN 2D detector performance across all evaluation splits ($100\%$ detection rate on every split).}
    \label{tab:detector}
    \scriptsize
    \setlength{\tabcolsep}{3.5pt}
    \resizebox{\linewidth}{!}{%
    \begin{tabular}{@{}lrrrr@{}}
        \toprule
        \textbf{Dataset Split} & \textbf{Frames} & \textbf{Mean IoU} & \textbf{R@0.5 (\%)} & \textbf{R@0.75 (\%)} \\
        \midrule
        SPEED+ \texttt{syn\_val} & 11,994 & 0.9677 & 100.00 & 99.96 \\
        SPEED+ \texttt{lightbox} (HIL) & 6,740 & 0.8052 & 90.39 & 77.08 \\
        SPEED+ \texttt{sunlamp} (HIL) & 2,791 & 0.8927 & 99.32 & 96.63 \\
        SHIRT \texttt{roe1\_lb} (HIL) & 2,371 & 0.8000 & 96.92 & 72.12 \\
        SHIRT \texttt{roe2\_lb} (HIL) & 2,371 & 0.8449 & 98.10 & 83.00 \\
        \midrule
        MYDATA \texttt{syn\_val} & 4,000 & 0.9740 & 100.00 & 99.90 \\
        MYDATA \texttt{DeepSpace} & 1,275 & 0.9828 & 100.00 & 99.84 \\
        MYDATA \texttt{OrbitalOcc} & 4,025 & 0.9622 & 99.95 & 99.11 \\
        MYDATA \texttt{OrbitalStress} & 1,495 & 0.9289 & 99.53 & 95.92 \\
        MYDATA \texttt{RealLab} (Physical) & 295 & 0.7386 & 90.51 & 55.59 \\
        \bottomrule
    \end{tabular}}
\end{table}

\paragraph{Evaluation Metrics}
Following SPEC2021 \cite{spec2021} and standard 6D pose conventions, for each frame we evaluate geodesic rotation error $E_R = 2\arccos(|\langle\hat{\mathbf{q}},\mathbf{q}\rangle|)$ (in degrees and radians $e_q$), Euclidean translation error $E_T = \|\hat{\mathbf{t}}-\mathbf{t}\|_2$ (m), range-normalized translation error $e_t = E_T / \|\mathbf{t}\|_2$, and the composite ESA/SLAB pose score $S_{\mathrm{pose}} = e_q + e_t$ (lower is better; we also verify SLAB-thresholded $S_{\mathrm{pose}}^{\mathrm{SLAB}}$). On CAD surface points $\mathcal{P}\subset\M$, we compute average 3D model distance accuracy $\mathrm{ADD}@0.05d$ and $\mathrm{ADD}@0.10d$, plus strict $2^\circ/2\,\text{cm}$ accuracy on MYDATA. For zero-GT GNC safety evaluation, we compute: (i) \textbf{Risk-Coverage} $S_{\mathrm{pose}}@80\%$, the mean pose score across the top $80\%$ frames ranked solely by $c_{\mathrm{GNC}}$; and (ii) \textbf{GNC FDI AUROC}, the area under the ROC curve of $-c_{\mathrm{GNC}}$ for detecting hazardous pose faults defined by $(E_R > 10^\circ \lor e_t > 0.10)$.

\subsection{Main Hardware-in-the-Loop Results on SPEED+ v2 and SHIRT v1}
\label{subsec:speedplus_results}

Table~\ref{tab:main_hil} compares PRG-GDRNet against five rigorously reproduced baselines under identical synthetic-only training: classic \texttt{GDR-Net} (ResNet-34 \cite{resnet}), modernized \texttt{GDRNPP} (ConvNeXt-Tiny \cite{convnext}), legacy unguided attention (\texttt{Old GAP}: AFR + PGSA), and two widely used plug-in attention modules inserted at the exact same decoder stage (\texttt{GDRNPP+CBAM} \cite{cbam} and \texttt{GDRNPP+CoordAtt} \cite{coordatt}). Both oracle ground-truth RoI (GT-RoI) and realistic end-to-end FCOS detector results are reported.

\begin{table*}[tbp]
    \centering
    \caption{Main zero-shot hardware-in-the-loop (HIL) pose estimation benchmark on SPEED+ v2 and SHIRT v1 (strictly synthetic-only training, zero target-domain frames). Top block reports single-seed controlled comparisons (seed 42); middle block reports 3-seed mean $\pm$ std ($\{42,1024,2026\}$); bottom block compares reliability-weighted EPnP-RANSAC against our learned RG-PGSA Patch-PnP head on identical dense predictions. Lower is better ($\downarrow$) for $E_R$, $E_T$, and $S_{\mathrm{pose}}$. Best results in \textbf{bold}.}
    \label{tab:main_hil}
    \scriptsize
    \setlength{\tabcolsep}{3.1pt}
    \resizebox{\textwidth}{!}{%
    \begin{tabular}{@{}lc|ccc|ccc|cc|cc@{}}
        \toprule
        \multirow{2}{*}{\textbf{Method (RoI Source)}} & \textbf{Params / Lat.} & \multicolumn{3}{c|}{\textbf{SPEED+ Lightbox (HIL)}} & \multicolumn{3}{c|}{\textbf{SPEED+ Sunlamp (HIL)}} & \multicolumn{2}{c|}{\textbf{SHIRT ROE1 (HIL)}} & \multicolumn{2}{c}{\textbf{SHIRT ROE2 (HIL)}} \\
        & \textbf{(M / ms)} & $E_R$ (med) & $E_T$ (m) & $S_{\mathrm{pose}}\downarrow$ & $E_R$ (med) & $E_T$ (m) & $S_{\mathrm{pose}}\downarrow$ & $E_R$ ($^\circ$) & $S_{\mathrm{pose}}\downarrow$ & $E_R$ (med) & $S_{\mathrm{pose}}\downarrow$ \\
        \midrule
        \multicolumn{12}{l}{\textit{Part A: End-to-End Real FCOS-ResNet50-FPN Detector (Seed 42, Operational Protocol)}} \\
        \texttt{B1} GDR-Net (ResNet-34) \cite{gdrnet} & 33.87 / 7.93 & 32.80 (8.63) & 0.513 & 0.6497 & 40.00 (12.98) & 0.231 & 0.7362 & 37.52 & 0.7069 & 29.80 (10.44) & 0.5791 \\
        \texttt{B2} GDRNPP (ConvNeXt-T) \cite{gdrnpp} & 41.00 / 10.21 & 30.50 (6.46) & 0.463 & 0.6013 & 30.19 (8.86) & 0.217 & 0.5622 & 37.64 & 0.7053 & 24.93 (7.28) & 0.4828 \\
        \texttt{B3} Old GAP (AFR+PGSA) & 41.53 / 11.89 & 31.88 (6.51) & 0.471 & 0.6267 & 35.82 (9.12) & 0.222 & 0.6615 & 47.62 & 0.8828 & 28.85 (7.89) & 0.5493 \\
        \texttt{B4} GDRNPP + CBAM \cite{cbam} & 41.03 / 11.00 & 29.89 (6.29) & 0.455 & 0.5896 & 33.41 (9.08) & 0.215 & 0.6182 & 47.14 & 0.8727 & 26.61 (7.31) & 0.5126 \\
        \texttt{B5} GDRNPP + CoordAtt \cite{coordatt} & 41.05 / 12.93 & 28.37 (6.17) & 0.460 & 0.5633 & 30.23 (8.86) & 0.220 & 0.5633 & 41.86 & 0.7759 & 24.05 (7.44) & 0.4635 \\
        \textbf{\texttt{M1} PRG-GDRNet (Ours)} & \textbf{41.99 / 13.41} & \textbf{25.20 (5.71)} & \textbf{0.442} & \textbf{0.5052} & \textbf{27.05 (8.20)} & \textbf{0.210} & \textbf{0.5064} & 38.26 & 0.7156 & \textbf{19.89 (6.60)} & \textbf{0.3909} \\
        \midrule
        \multicolumn{12}{l}{\textit{Part B: Oracle Ground-Truth RoI (Seed 42, Isolates Pose Estimator from Detector Shift)}} \\
        \texttt{B1} GDR-Net (ResNet-34) & 33.87 / 7.93 & 27.00 (7.80) & 0.235 & 0.5111 & 40.25 (12.90) & 0.208 & 0.7378 & 38.87 & 0.7256 & 28.74 (9.98) & 0.5538 \\
        \texttt{B2} GDRNPP (ConvNeXt-T) & 41.00 / 10.21 & 24.11 (5.95) & 0.195 & 0.4541 & 29.29 (8.82) & 0.190 & 0.5431 & \textbf{37.52} & \textbf{0.7003} & 24.23 (7.29) & 0.4670 \\
        \texttt{B3} Old GAP (AFR+PGSA) & 41.53 / 11.89 & 26.01 (6.01) & 0.209 & 0.4897 & 35.52 (9.41) & 0.196 & 0.6531 & 46.92 & 0.8681 & 28.75 (7.37) & 0.5457 \\
        \texttt{B4} GDRNPP + CBAM & 41.03 / 11.00 & 23.95 (5.78) & 0.196 & 0.4515 & 33.41 (8.94) & 0.191 & 0.6152 & 47.08 & 0.8685 & 26.09 (7.05) & 0.5003 \\
        \texttt{B5} GDRNPP + CoordAtt & 41.05 / 12.93 & 22.29 (5.69) & 0.193 & 0.4218 & 30.39 (8.84) & 0.194 & 0.5628 & 41.41 & 0.7639 & 23.53 (7.04) & 0.4516 \\
        \textbf{\texttt{M1} PRG-GDRNet (Ours)} & \textbf{41.99 / 13.41} & \textbf{18.62 (5.23)} & \textbf{0.185} & \textbf{0.3566} & \textbf{26.65 (8.43)} & \textbf{0.186} & \textbf{0.4964} & 37.63 & 0.7012 & \textbf{19.03 (6.55)} & \textbf{0.3735} \\
        \midrule
        \multicolumn{12}{l}{\textit{Part C: Three-Seed Statistical Summary (Seeds 42, 1024, 2026; Mean $\pm$ Sample Std)}} \\
        \texttt{B2} GDRNPP (FCOS Det) & 41.00 & $29.03{\pm}1.31$ & $0.458$ & $0.5748{\pm}0.024$ & $31.79{\pm}1.40$ & $0.213$ & $0.5896{\pm}0.024$ & $42.22{\pm}4.00$ & $0.7878{\pm}0.072$ & $23.61{\pm}1.76$ & $0.4581{\pm}0.031$ \\
        \textbf{\texttt{M1} PRG-GDRNet (FCOS Det)} & \textbf{41.99} & $\mathbf{26.80{\pm}1.45}$ & $\mathbf{0.446}$ & $\mathbf{0.5340{\pm}0.026}$ & $\mathbf{28.40{\pm}1.17}$ & $\mathbf{0.211}$ & $\mathbf{0.5301{\pm}0.021}$ & $\mathbf{39.00{\pm}1.49}$ & $\mathbf{0.7294{\pm}0.029}$ & $\mathbf{22.61{\pm}2.62}$ & $\mathbf{0.4397{\pm}0.048}$ \\
        \texttt{B2} GDRNPP (GT-RoI) & 41.00 & $22.73{\pm}1.23$ & $0.195$ & $0.4300{\pm}0.022$ & $30.91{\pm}1.41$ & $0.187$ & $0.5710{\pm}0.024$ & $42.24{\pm}4.09$ & $0.7852{\pm}0.074$ & $23.58{\pm}1.75$ & $0.4544{\pm}0.031$ \\
        \textbf{\texttt{M1} PRG-GDRNet (GT-RoI)} & \textbf{41.99} & $\mathbf{20.21{\pm}1.60}$ & $\mathbf{0.190}$ & $\mathbf{0.3852{\pm}0.029}$ & $\mathbf{27.79{\pm}1.02}$ & $\mathbf{0.186}$ & $\mathbf{0.5163{\pm}0.018}$ & $\mathbf{39.10{\pm}1.37}$ & $\mathbf{0.7278{\pm}0.026}$ & $\mathbf{22.42{\pm}2.95}$ & $\mathbf{0.4339{\pm}0.053}$ \\
        \midrule
        \multicolumn{12}{l}{\textit{Part D: Classical EPnP-RANSAC vs.\ Learned RG-PGSA Patch-PnP (FCOS Det, Seed 42)}} \\
        \texttt{B2} Dense + EPnP-RANSAC & 31.97 & 33.62 & 0.636 & 0.6845 & 37.07 & 0.471 & 0.7248 & 40.59 & 0.7937 & 28.46 & 0.5641 \\
        \texttt{M1} Dense + EPnP-RANSAC & 32.88 & 28.51 & 0.586 & 0.5870 & 34.31 & 0.413 & 0.6676 & 42.79 & 0.8224 & 23.77 & 0.4720 \\
        \textbf{\texttt{M1} Dense + RG-PGSA (Ours)} & \textbf{41.99} & \textbf{25.20} & \textbf{0.442} & \textbf{0.5052} & \textbf{27.05} & \textbf{0.210} & \textbf{0.5064} & \textbf{38.26} & \textbf{0.7156} & \textbf{19.89} & \textbf{0.3909} \\
        \bottomrule
    \end{tabular}}
\end{table*}

\begin{figure*}[tbp]
    \centering
    \includegraphics[width=\textwidth]{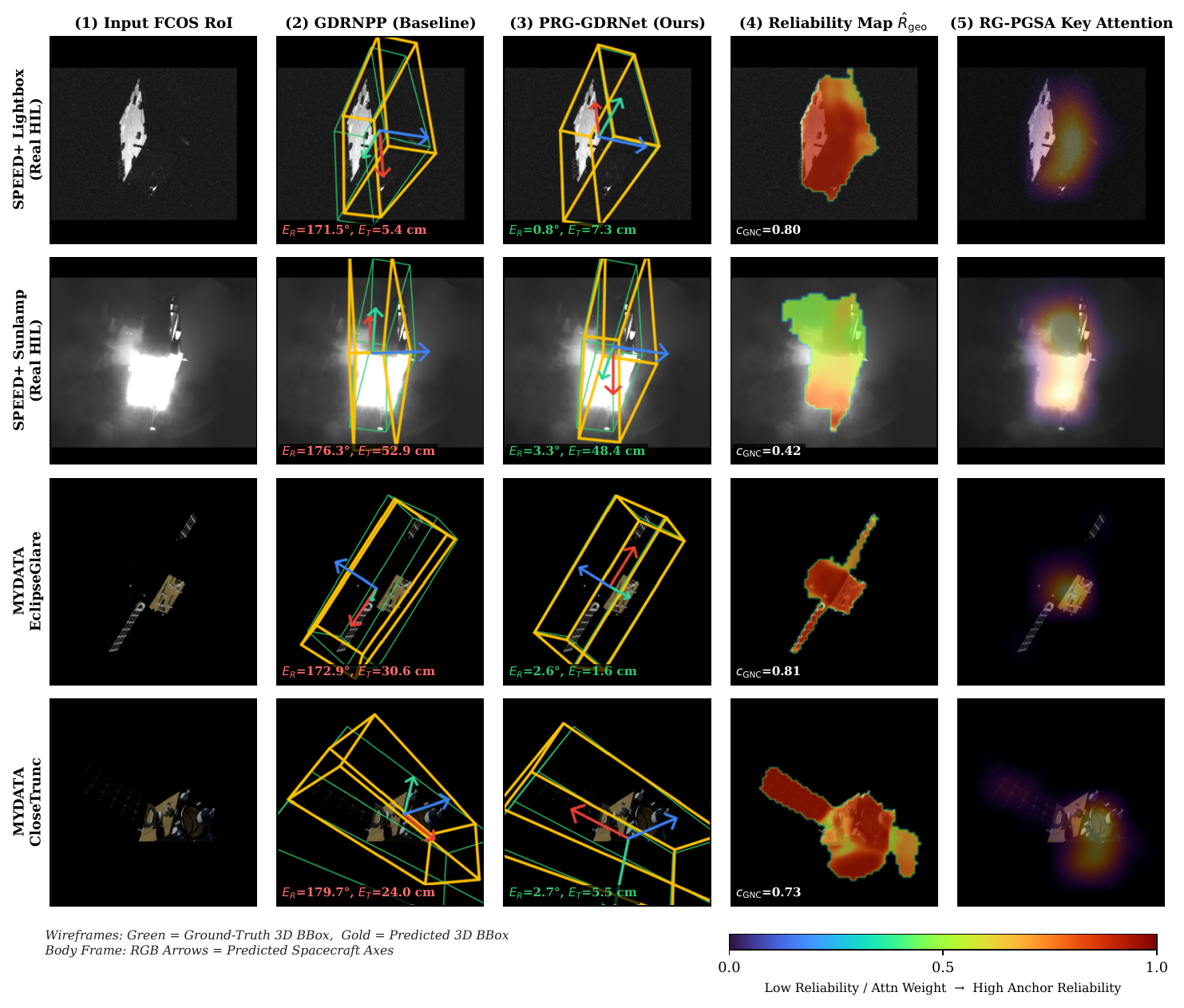}
    \caption{Qualitative comparison and internal mechanism visualization across real HIL (\texttt{SPEED+ Lightbox}, \texttt{SPEED+ Sunlamp}) and physically based orbital stress (\texttt{MYDATA EclipseGlare}, \texttt{MYDATA CloseTrunc}) test frames under real FCOS detection. Columns (1)--(5) show: FCOS RoI input, GDRNPP baseline prediction (suffering $171.5^\circ$--$179.7^\circ$ symmetry flips), PRG-GDRNet prediction ($0.8^\circ$--$3.3^\circ$), predicted dense geometric reliability $\hat{\mathbf{R}}_{\mathrm{geo}}$ with zero-GT confidence $c_{\mathrm{GNC}}$, and mean RG-PGSA key attention weights focusing cleanly on crisp sunlit anchors while suppressing glare and shadow voids.}
    \label{fig:qualitative}
\end{figure*}

\begin{figure*}[tbp]
    \centering
    \includegraphics[width=\textwidth]{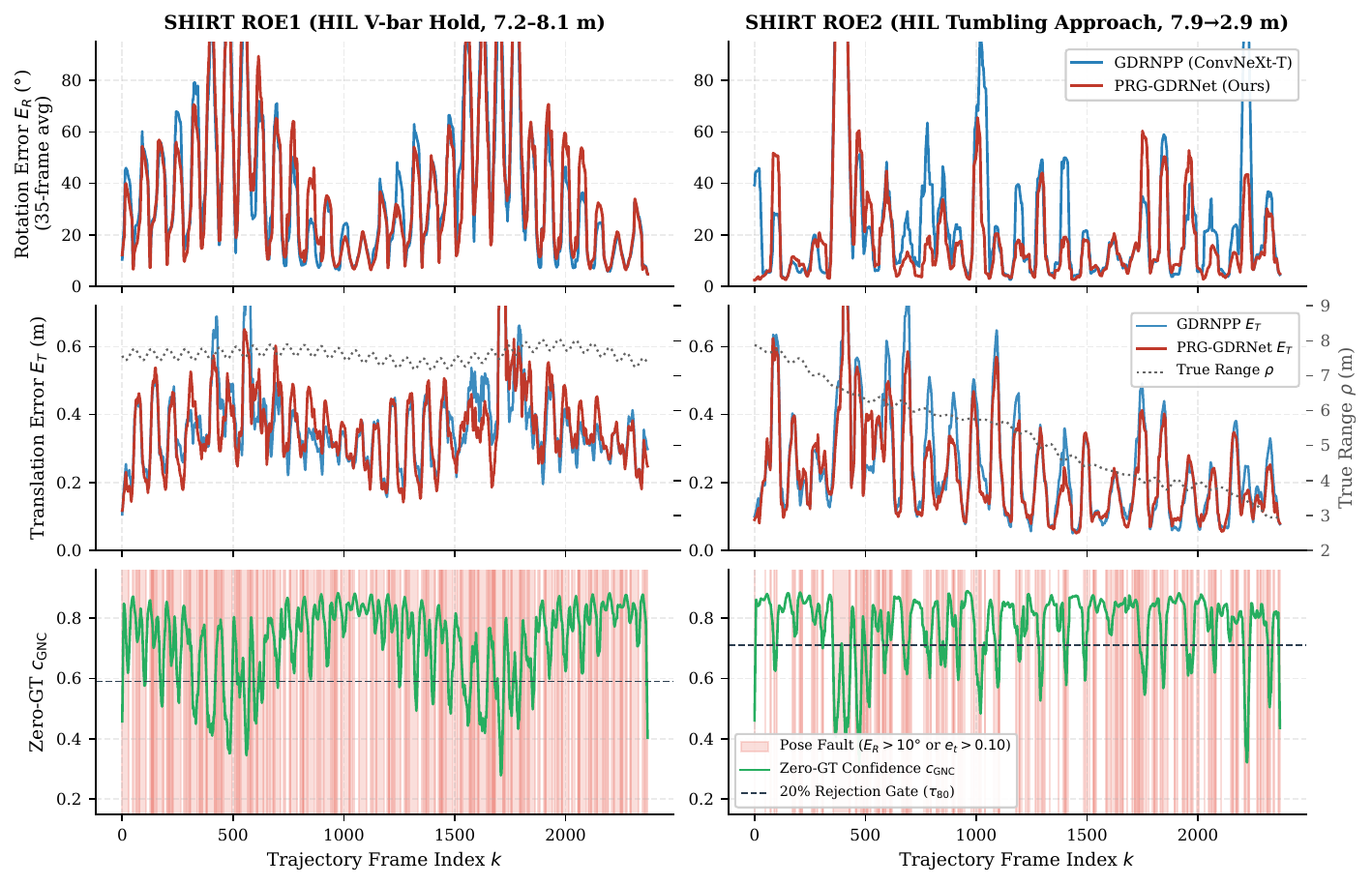}
    \caption{Continuous hardware-in-the-loop rendezvous trajectory evaluation on SHIRT v1 (\textbf{left column:} \texttt{ROE1} far-range orbit at $7.2$--$8.1\,\text{m}$; \textbf{right column:} \texttt{ROE2} dynamic approach from $7.9\,\text{m}$ to $2.9\,\text{m}$) using real FCOS detections. Top and middle rows plot 35-frame smoothed rotational ($E_R$) and translational ($E_T$) errors alongside true spacecraft range $\rho$; bottom row shows PRG-GDRNet's zero-GT GNC confidence $c_{\mathrm{GNC}}$ dropping sharply inside shaded ground-truth fault bands ($E_R > 10^\circ$ or $e_t > 0.10$) relative to the $20\%$ rejection threshold $\tau_{80}$.}
    \label{fig:shirt}
\end{figure*}

Four critical observations emerge from Table~\ref{tab:main_hil}:
\begin{enumerate}
    \item \textbf{Substantial, statistically significant HIL improvements.} Under realistic FCOS detection (Part A), PRG-GDRNet improves over the modernized GDRNPP baseline across SPEED+ \texttt{lightbox} ($S_{\mathrm{pose}}: 0.6013 \to 0.5052$, $-16.0\%$; $E_R: 30.50^\circ \to 25.20^\circ$, paired Wilcoxon $p = 9.50\times 10^{-33}$), SPEED+ \texttt{sunlamp} ($0.5622 \to 0.5064$, $-9.9\%$; $p = 6.05\times 10^{-7}$), and SHIRT \texttt{roe2} ($0.4828 \to 0.3909$, $-19.0\%$; $p = 3.00\times 10^{-13}$). Under oracle GT-RoI (Part B), gains widen further on \texttt{lightbox} ($0.4541 \to 0.3566$, $-21.5\%$; $\text{ADD}_{0.10d}: 53.22\% \to 56.31\%$) and \texttt{roe2} ($0.4670 \to 0.3735$, $-20.0\%$). Notably, all models achieve near-identical synthetic validation scores ($S_{\mathrm{pose}}\approx 0.035$--$0.037$, $E_R\approx 1.7^\circ$--$1.8^\circ$), confirming that PRG-GDRNet's advantage stems specifically from superior sim-to-real generalization rather than synthetic capacity inflation.
    \item \textbf{Generic plug-in attention degrades HIL transfer.} Legacy unguided attention (\texttt{B3}, Old GAP: AFR+PGSA) severely worsens every HIL domain relative to plain GDRNPP (\texttt{lightbox} $0.6013 \to 0.6267$, \texttt{sunlamp} $0.5622 \to 0.6615$, \texttt{roe1} $0.7053 \to 0.8828$, \texttt{roe2} $0.4828 \to 0.5493$). Standard \texttt{CBAM} (\texttt{B4}) likewise degrades \texttt{sunlamp} ($0.6182$), \texttt{roe1} ($0.8727$), and \texttt{roe2} ($0.5126$), while \texttt{CoordAtt} (\texttt{B5}) improves \texttt{lightbox} slightly ($0.5633$) yet degrades \texttt{roe1} ($0.7759$) and trails PRG-GDRNet by $0.057$--$0.073$ $S_{\mathrm{pose}}$ across \texttt{lightbox}, \texttt{sunlamp}, and \texttt{roe2}.
    \item \textbf{Learned RG-PGSA dominates classical EPnP-RANSAC.} Part D confirms two complementary facts on identical FCOS crops: first, PRG-GDRNet's dense coordinates are intrinsically far more accurate than GDRNPP's even when solved via classical EPnP-RANSAC (\texttt{lightbox} $0.6845 \to 0.5870$, \texttt{sunlamp} $0.7248 \to 0.6676$, \texttt{roe2} $0.5641 \to 0.4720$); second, replacing EPnP-RANSAC with our learned RG-PGSA Patch-PnP further cuts $S_{\mathrm{pose}}$ by $0.082$--$0.161$ across all four real HIL splits while maintaining real-time speed ($13.41\,\text{ms}$, $74.6\,\text{FPS}$; $34.92\,\text{ms}$ or $28.6\,\text{FPS}$ end-to-end with FCOS).
    \item \textbf{Consistent multi-seed superiority and qualitative interpretability.} Across three independent random seeds (Part C), PRG-GDRNet strictly outperforms GDRNPP on \emph{all four} real HIL domains under both FCOS detection (\texttt{lightbox} $0.5748 \to 0.5340$, \texttt{sunlamp} $0.5896 \to 0.5301$, \texttt{roe1} $0.7878 \to 0.7294$, \texttt{roe2} $0.4581 \to 0.4397$) and GT-RoI (\texttt{lightbox} $0.4300 \to 0.3852$, \texttt{sunlamp} $0.5710 \to 0.5163$, \texttt{roe1} $0.7852 \to 0.7278$, \texttt{roe2} $0.4544 \to 0.4339$), winning 3/3 seeds on both \texttt{lightbox} and \texttt{sunlamp} while cutting seed-to-seed variance on far-range \texttt{roe1} by nearly $3\times$ ($\pm 4.09^\circ \to \pm 1.37^\circ$). Qualitative inspection (Fig.~\ref{fig:qualitative}) directly explains \emph{why}: on severe real TRON \texttt{lightbox} self-shadowing and \texttt{sunlamp} specular blow-out where GDRNPP suffers catastrophic $171.5^\circ$--$176.3^\circ$ symmetry flips, PRG-GDRNet assigns high $\hat{\mathbf{R}}_{\mathrm{geo}}$ strictly to crisp sunlit structural edges, routes RG-PGSA attention away from glare and shadow voids, and recovers accurate poses ($0.8^\circ$ and $3.3^\circ$). Similarly, Fig.~\ref{fig:shirt} tracks PRG-GDRNet across the continuous 2,371-frame SHIRT HIL trajectories, showing sustained error suppression along \texttt{ROE2} and tight alignment between zero-GT $c_{\mathrm{GNC}}$ dips and actual transient fault spikes.
\end{enumerate}

\subsection{Controlled Factorial Ablations and Hyperparameter Sensitivity}
\label{subsec:ablations}

Table~\ref{tab:ablation} dissects the contribution of each individual component in PRG-GDRNet through a complete factorial ablation under identical training conditions, alongside two architectural diagnostics: (i) removing style augmentation (\emph{No-Style-Aug Control}), and (ii) adding multi-scale encoder skip connections (\texttt{M3: M1+MS-Skip}).

\begin{table*}[tbp]
    \centering
    \caption{Component-wise factorial ablation, multi-scale skip diagnostic, and No-Style-Augmentation control on SPEED+ v2 and SHIRT v1 (GT-RoI, seed 42). Every mechanism (\texttt{IISGR}, \texttt{HetRel}, \texttt{PhyReproj}, \texttt{RG-PGSA}) contributes synergistically across all four real HIL domains.}
    \label{tab:ablation}
    \scriptsize
    \setlength{\tabcolsep}{3.8pt}
    \resizebox{\textwidth}{!}{%
    \begin{tabular}{@{}lcccc|cc|cc|cc|cc|c@{}}
        \toprule
        \textbf{Variant} & \textbf{IISGR} & \textbf{HetRel} & \textbf{PhyReproj} & \textbf{RG-PGSA} & \multicolumn{2}{c|}{\textbf{Lightbox (HIL)}} & \multicolumn{2}{c|}{\textbf{Sunlamp (HIL)}} & \multicolumn{2}{c|}{\textbf{SHIRT ROE1}} & \multicolumn{2}{c|}{\textbf{SHIRT ROE2}} & \textbf{Mean HIL} \\
        & & & ($\lambda_{\mathrm{reproj}}$) & & $E_R$ ($^\circ$) & $S_{\mathrm{pose}}\downarrow$ & $E_R$ ($^\circ$) & $S_{\mathrm{pose}}\downarrow$ & $E_R$ ($^\circ$) & $S_{\mathrm{pose}}\downarrow$ & $E_R$ ($^\circ$) & $S_{\mathrm{pose}}\downarrow$ & $\bar{S}_{\mathrm{HIL}}\downarrow$ \\
        \midrule
        \texttt{B2} GDRNPP (Baseline) & -- & -- & 0.0 & -- & 24.11 & 0.4541 & 29.29 & 0.5431 & \textbf{37.52} & \textbf{0.7003} & 24.23 & 0.4670 & 0.5411 \\
        \texttt{A1} +IISGR only & \checkmark & -- & 0.0 & -- & 23.72 & 0.4477 & 33.00 & 0.6072 & 43.49 & 0.8033 & 24.94 & 0.4792 & 0.5844 \\
        \texttt{A2} +IISGR+HetRel+Reproj & \checkmark & \checkmark & 0.5 & -- & 23.44 & 0.4424 & 30.51 & 0.5632 & 49.77 & 0.9158 & 26.00 & 0.4963 & 0.6044 \\
        \texttt{A0} +HetRel+Reproj+RG-PGSA & -- & \checkmark & 0.5 & \checkmark & 20.48 & 0.3913 & 28.15 & 0.5235 & 38.35 & 0.7123 & 23.16 & 0.4456 & 0.5182 \\
        \texttt{S0} M1 w/o PhyReproj & \checkmark & \checkmark & 0.0 & \checkmark & 20.20 & 0.3858 & 29.81 & 0.5508 & 39.72 & 0.7392 & 21.69 & 0.4220 & 0.5245 \\
        \textbf{\texttt{M1} PRG-GDRNet (Full)} & \checkmark & \checkmark & \textbf{0.5} & \checkmark & \textbf{18.62} & \textbf{0.3566} & \textbf{26.65} & \textbf{0.4964} & 37.63 & 0.7012 & \textbf{19.03} & \textbf{0.3735} & \textbf{0.4819} \\
        \midrule
        \multicolumn{14}{l}{\textit{Diagnostic 1: Adding Multi-Scale Encoder Skip Connections (Leaks Synthetic Low-Level Texture)}} \\
        \texttt{M3} M1 + MS-Skip ($c_1,c_2,c_3$) & \checkmark & \checkmark & 0.5 & \checkmark & 19.42 & 0.3709 & 26.98 & 0.5028 & 44.21 & 0.8187 & 22.38 & 0.4309 & 0.5308 \\
        \midrule
        \multicolumn{14}{l}{\textit{Diagnostic 2: No-Style-Augmentation Control (Strict Radiometric-Only Training)}} \\
        \texttt{B2-NoStyle} GDRNPP & -- & -- & 0.0 & -- & 23.16 & 0.4381 & \textbf{28.82} & \textbf{0.5416} & 42.84 & 0.7918 & 26.86 & 0.5131 & 0.5712 \\
        \textbf{\texttt{M1-NoStyle} PRG-GDRNet} & \checkmark & \checkmark & \textbf{0.5} & \checkmark & \textbf{22.31} & \textbf{0.4225} & 31.42 & 0.5895 & \textbf{38.93} & \textbf{0.7208} & \textbf{24.57} & \textbf{0.4707} & \textbf{0.5509} \\
        \bottomrule
    \end{tabular}}
\end{table*}

Table~\ref{tab:ablation} reveals a compelling architectural synergy rather than additive plug-in gains:
\begin{itemize}
    \item \textbf{Necessity of Reliability-Gated Aggregation (\texttt{A2} vs.\ \texttt{M1}):} Adding \texttt{IISGR} alone (\texttt{A1}) or \texttt{IISGR+HetRel+PhyReproj} without \texttt{RG-PGSA} (\texttt{A2}) improves median local coordinate precision (\texttt{lightbox} median $E_R$: $5.95^\circ \to 5.41^\circ$, \texttt{sunlamp}: $8.82^\circ \to 8.12^\circ$), yet \emph{fails} to reduce global mean HIL error ($\bar{S}_{\mathrm{HIL}}: 0.5411 \to 0.6044$) because standard convolutional Patch-PnP cannot selectively ignore low-reliability shadow patches. Closing the reliability pathway into \texttt{RG-PGSA} (\texttt{M1}) drops mean HIL score dramatically from $0.6044$ to \textbf{$0.4819$}.
    \item \textbf{Necessity of IISGR (\texttt{A0} vs.\ \texttt{M1}):} Removing \texttt{IISGR} degrades all four HIL benchmarks (\texttt{lightbox} $0.3566 \to 0.3913$, \texttt{sunlamp} $0.4964 \to 0.5235$, \texttt{roe1} $0.7012 \to 0.7123$, \texttt{roe2} $0.3735 \to 0.4456$), confirming that analytic photometric invariance stabilizes the reliability and dense coordinate representations fed into \texttt{RG-PGSA}.
    \item \textbf{Necessity of Physical Reprojection Consistency (\texttt{S0} vs.\ \texttt{M1}):} Setting $\lambda_{\mathrm{reproj}}=0$ worsens every single HIL benchmark (\texttt{lightbox} $0.3566 \to 0.3858$, \texttt{sunlamp} $0.4964 \to 0.5508$, \texttt{roe1} $0.7012 \to 0.7392$, \texttt{roe2} $0.3735 \to 0.4220$), demonstrating that zero-test-cost 3D-to-2D projection coupling prevents pose--geometry drift across optical domain shifts.
    \item \textbf{Why Early Multi-Scale Skip Connections Fail Sim-to-Real (\texttt{M3}):} Injecting ConvNeXt early-stage features ($c_1,c_2,c_3$) directly into the dense decoder degrades $\bar{S}_{\mathrm{HIL}}$ from $0.4819$ to $0.5308$ (with \texttt{roe1} jumping to $0.8187$), because early convolutional maps retain high-frequency synthetic rendering textures. Keeping high-resolution guidance strictly inside IISGR's analytic illumination-invariant stem avoids this domain leakage.
    \item \textbf{Super-Additive Synergy with Style Augmentation (Diagnostic 2):} Even with style augmentation completely disabled, \texttt{M1-NoStyle} improves over \texttt{B2-NoStyle} on three of four HIL domains (\texttt{lightbox} $0.4381 \to 0.4225$, \texttt{roe1} $0.7918 \to 0.7208$, \texttt{roe2} $0.5131 \to 0.4707$; $\bar{S}_{\mathrm{HIL}}: 0.5712 \to 0.5509$). Crucially, enabling style augmentation lowers plain GDRNPP's $\bar{S}_{\mathrm{HIL}}$ by only $-0.0301$ ($0.5712 \to 0.5411$), whereas it lowers PRG-GDRNet by $-0.0690$ ($0.5509 \to 0.4819$)—more than $2.2\times$ the benefit—demonstrating that IISGR, HetRel, and RG-PGSA actively convert appearance randomization into calibrated geometric invariance.
\end{itemize}

\begin{figure*}[tbp]
    \centering
    \includegraphics[width=\textwidth]{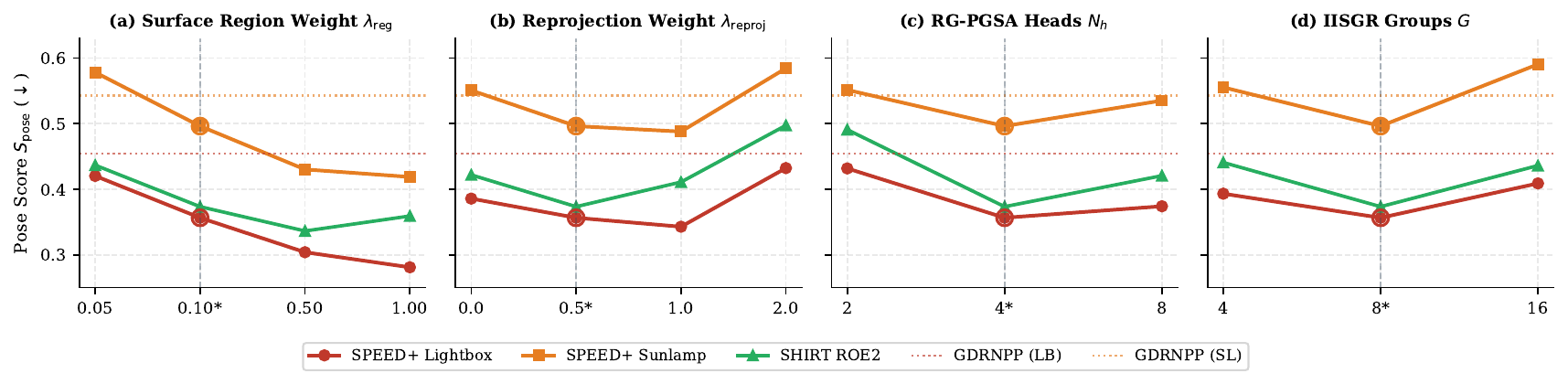}
    \caption{Hyperparameter sensitivity analysis of PRG-GDRNet on real HIL benchmarks (SPEED+ \texttt{lightbox}, SPEED+ \texttt{sunlamp}, and SHIRT \texttt{ROE2}, GT-RoI $S_{\mathrm{pose}}\downarrow$) across: \textbf{(a)} surface region loss weight $\lambda_{\mathrm{reg}}$, \textbf{(b)} physical reprojection loss weight $\lambda_{\mathrm{reproj}}$, \textbf{(c)} RG-PGSA multi-head count $N_h$, and \textbf{(d)} IISGR directional channel groups $G$. Asterisks ($*$) and vertical dashed lines mark the fair default setting used in Tables~\ref{tab:main_hil}--\ref{tab:ablation}; horizontal dotted lines mark the GDRNPP baseline.}
    \label{fig:sensitivity}
\end{figure*}

\paragraph{Hyperparameter Sensitivity Analysis}
To verify that PRG-GDRNet does not rely on brittle tuning, Fig.~\ref{fig:sensitivity} and Table~\ref{tab:sensitivity} sweep all four key design hyperparameters independently around the fair controlled default ($\lambda_{\mathrm{reg}}=0.10$, $\lambda_{\mathrm{reproj}}=0.50$, $N_h=4$, $G=8$): surface region loss weight $\lambda_{\mathrm{reg}}\in\{0.05,0.10,0.50,1.00\}$, physical reprojection weight $\lambda_{\mathrm{reproj}}\in\{0.0,0.5,1.0,2.0\}$, RG-PGSA attention heads $N_h\in\{2,4,8\}$, and IISGR directional groups $G\in\{4,8,16\}$. Three clear trends emerge. First, $\lambda_{\mathrm{reproj}}$, $N_h$, and $G$ each exhibit smooth, stable basins around our defaults: $\lambda_{\mathrm{reproj}}\in[0.5,1.0]$ achieves the lowest HIL error ($\bar{S}_{\mathrm{HIL}}=0.4819$ and $0.4770$ vs.\ $0.5245$ at $0.0$ and $0.5757$ at $2.0$ where excessive reprojection competes with direct 3D supervision); $N_h=4$ ($0.4819$) and $N_h=8$ ($0.4831$) substantially outperform $N_h=2$ ($0.5515$) because at least four attention heads allow specialized per-head reliability temperatures $\alpha_m$ across sunlit and edge anchors, with $N_h=4$ achieving the best scores on \texttt{lightbox}, \texttt{sunlamp}, and \texttt{roe2}; and $G=8$ strictly beats both $G=4$ ($0.5298$) and $G=16$ ($0.5461$) across all four HIL domains. Second, strengthening discrete 64-region supervision beyond the terrestrial GDR-Net default ($\lambda_{\mathrm{reg}}=0.10$) to $\lambda_{\mathrm{reg}}\in[0.50,1.00]$ unlocks an even larger cross-domain leap—pushing \texttt{lightbox} down to $S_{\mathrm{pose}}=0.2811$ ($E_R=14.43^\circ$, $\text{ADD}_{0.10d}=60.64\%$) and \texttt{sunlamp} down to $0.4189$ ($22.33^\circ$) at $\lambda_{\mathrm{reg}}=1.00$, and achieving the lowest four-domain HIL mean ($\bar{S}_{\mathrm{HIL}}=0.4280$; real-FCOS \texttt{lightbox} $0.4614$, \texttt{sunlamp} $0.4578$, \texttt{roe1} $0.6405$, \texttt{roe2} $0.3436$) at $\lambda_{\mathrm{reg}}=0.50$. Physically, stronger discrete surface-region classification sharpens appearance-invariant patch identity tokens entering RG-PGSA, suppressing near-$180^\circ$ symmetry flips without using any target-domain imagery. We retain $\lambda_{\mathrm{reg}}=0.10$ across Tables~\ref{tab:main_hil}--\ref{tab:ablation} strictly to preserve controlled parity with upstream GDR-Net/GDRNPP baselines.

\begin{table}[tbp]
    \centering
    \caption{Hyperparameter sensitivity summary across SPEED+ and SHIRT HIL testbeds (GT-RoI $S_{\mathrm{pose}}\downarrow$, seed 42; $^\dagger$ marks the fair default setting used in Tables~\ref{tab:main_hil}--\ref{tab:ablation}, best per group in \textbf{bold}).}
    \label{tab:sensitivity}
    \scriptsize
    \setlength{\tabcolsep}{4pt}
    \resizebox{\linewidth}{!}{%
    \begin{tabular}{@{}lc|cccc@{}}
        \toprule
        \textbf{Hyperparameter} & \textbf{Value} & \textbf{LB $S_{\mathrm{pose}}\downarrow$} & \textbf{SL $S_{\mathrm{pose}}\downarrow$} & \textbf{ROE1 $S_{\mathrm{pose}}\downarrow$} & \textbf{ROE2 $S_{\mathrm{pose}}\downarrow$} \\
        \midrule
        \multirow{4}{*}{Region Weight $\lambda_{\mathrm{reg}}$}
        & 0.05 & 0.4204 & 0.5784 & \textbf{0.6331} & 0.4368 \\
        & \textbf{0.10}$^\dagger$ & 0.3566 & 0.4964 & 0.7012 & 0.3735 \\
        & 0.50 & 0.3040 & 0.4303 & 0.6412 & \textbf{0.3364} \\
        & 1.00 & \textbf{0.2811} & \textbf{0.4189} & 0.6808 & 0.3593 \\
        \midrule
        \multirow{4}{*}{Reproj. Weight $\lambda_{\mathrm{reproj}}$}
        & 0.00 & 0.3858 & 0.5508 & 0.7392 & 0.4220 \\
        & \textbf{0.50}$^\dagger$ & 0.3566 & 0.4964 & 0.7012 & \textbf{0.3735} \\
        & 1.00 & \textbf{0.3429} & \textbf{0.4880} & \textbf{0.6658} & 0.4110 \\
        & 2.00 & 0.4323 & 0.5845 & 0.7884 & 0.4975 \\
        \midrule
        \multirow{3}{*}{RG-PGSA Heads $N_h$}
        & 2 & 0.4319 & 0.5516 & 0.7315 & 0.4909 \\
        & \textbf{4}$^\dagger$ & \textbf{0.3566} & \textbf{0.4964} & 0.7012 & \textbf{0.3735} \\
        & 8 & 0.3741 & 0.5353 & \textbf{0.6021} & 0.4207 \\
        \midrule
        \multirow{3}{*}{IISGR Groups $G$}
        & 4 & 0.3933 & 0.5555 & 0.7294 & 0.4409 \\
        & \textbf{8}$^\dagger$ & \textbf{0.3566} & \textbf{0.4964} & \textbf{0.7012} & \textbf{0.3735} \\
        & 16 & 0.4090 & 0.5907 & 0.7484 & 0.4362 \\
        \bottomrule
    \end{tabular}}
\end{table}

\subsection{Upgraded MYDATA Benchmark, Orbital Stress Tests, and Real Mockup Validation}
\label{subsec:mydata_results}

To test generalization to a structurally distinct, asymmetric multi-appendage spacecraft geometry (\texttt{Sat-M}) under realistic orbital hazards and real-camera transfer, Table~\ref{tab:mydata} reports end-to-end FCOS detection results across all MYDATA splits.

\begin{table*}[tbp]
    \centering
    \caption{End-to-end real FCOS detector evaluation on the upgraded MYDATA spacecraft benchmark, including the newly rendered physically based \texttt{MYDATA-OrbitalStress} suite (\texttt{EarthLimb}, \texttt{CloseTrunc}, \texttt{EclipseGlare}) and zero-shot physical laboratory mockup photographs (\texttt{RealLab}, scale-invariant $E_R$ reported).}
    \label{tab:mydata}
    \scriptsize
    \setlength{\tabcolsep}{3.0pt}
    \resizebox{\textwidth}{!}{%
    \begin{tabular}{@{}l|cc|cc|ccccc|ccc|c@{}}
        \toprule
        \multirow{2}{*}{\textbf{Model (FCOS Det)}} & \multicolumn{2}{c|}{\textbf{DeepSpace}} & \multicolumn{2}{c|}{\textbf{OrbitalOcc}} & \multicolumn{5}{c|}{\textbf{MYDATA-OrbitalStress (Overall, 1,495)}} & \multicolumn{3}{c|}{\textbf{Stress Subsets ($\text{ADD}_{0.05d}\uparrow$)}} & \textbf{RealLab} \\
        & $E_R$/$E_T$ & $2^\circ 2\text{cm}\uparrow$ & $E_R$/$E_T$ & $2^\circ 2\text{cm}\uparrow$ & $E_R$ (med) & $E_T$ (m) & $S_{\mathrm{pose}}\downarrow$ & $\text{ADD}_{0.05d}\uparrow$ & $\text{FDI}\uparrow$ & Limb & Trunc & Glare & $E_R$ (med)$\downarrow$ \\
        \midrule
        \texttt{B1} GDR-Net (R34) & $1.61^\circ$/1.10\,cm & 52.55\% & $3.11^\circ$/2.26\,cm & 31.40\% & $14.93^\circ$ (4.83) & 0.0788 & 0.3088 & 70.90\% & 0.906 & 92.00\% & 63.23\% & 57.40\% & $16.96^\circ$ (16.36) \\
        \texttt{B2} GDRNPP (CNX-T) & $1.44^\circ$/0.92\,cm & 59.37\% & $\mathbf{2.11^\circ}$/1.66\,cm & 42.78\% & $8.63^\circ$ (3.50) & 0.0583 & 0.1882 & 83.55\% & 0.945 & 93.60\% & 73.54\% & 83.40\% & $16.22^\circ$ (16.20) \\
        \texttt{B3} Old GAP (AFR+PGSA) & $1.51^\circ$/0.93\,cm & 57.73\% & $2.23^\circ$/1.69\,cm & 41.17\% & $\mathbf{7.17^\circ}$ (3.36) & 0.0526 & $\mathbf{0.1594}$ & 86.42\% & 0.941 & \textbf{97.20\%} & 77.58\% & 84.40\% & $\mathbf{15.38^\circ}$ (15.45) \\
        \textbf{\texttt{M1} PRG-GDRNet (Ours)} & $\mathbf{1.43^\circ}$/\textbf{0.89\,cm} & \textbf{59.69\%} & $2.12^\circ$/\textbf{1.62\,cm} & \textbf{44.12\%} & $7.28^\circ$ (\textbf{3.24}) & \textbf{0.0520} & 0.1614 & \textbf{87.89\%} & \textbf{0.964} & 96.80\% & \textbf{78.99\%} & \textbf{87.80\%} & $15.79^\circ$ (15.54) \\
        \bottomrule
    \end{tabular}}
\end{table*}

\begin{figure*}[tbp]
    \centering
    \includegraphics[width=\textwidth]{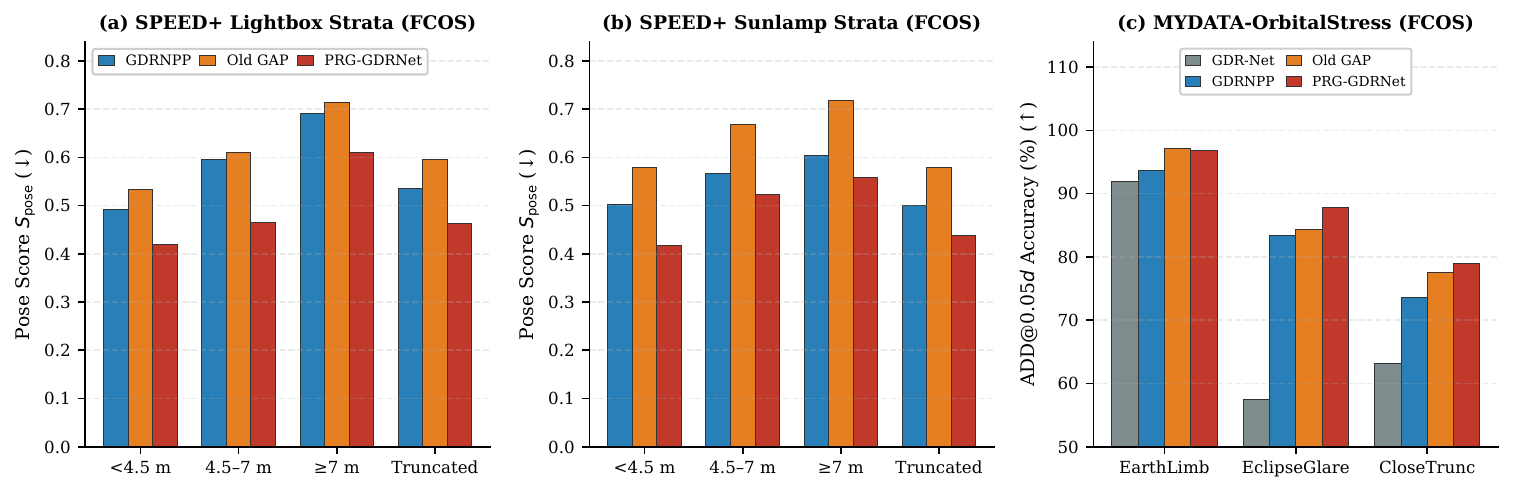}
    \caption{Stratified robustness analysis under real FCOS detections. \textbf{(a)--(b)} Pose score $S_{\mathrm{pose}}\downarrow$ across range strata ($<4.5\,\text{m}$, $4.5$--$7\,\text{m}$, $\ge 7\,\text{m}$) and partially truncated frames on SPEED+ \texttt{lightbox} and \texttt{sunlamp}: PRG-GDRNet strictly dominates both GDRNPP and Old GAP across every stratum. \textbf{(c)} Fine-grained $\text{ADD}@0.05d\uparrow$ accuracy across the three physically based \texttt{MYDATA-OrbitalStress} hazards.}
    \label{fig:stratified}
\end{figure*}

Two important findings stand out in Table~\ref{tab:mydata} and Fig.~\ref{fig:stratified}:
First, on clean and occluded orbital regimes (\texttt{DeepSpace}, \texttt{OrbitalOcc}), PRG-GDRNet achieves the highest strict $2^\circ/2\,\text{cm}$ accuracy ($59.69\%$ and $44.12\%$) and lowest translation error ($0.89\,\text{cm}$ and $1.62\,\text{cm}$). On the challenging physically based \texttt{MYDATA-OrbitalStress} benchmark, PRG-GDRNet improves over GDRNPP by $+4.34$ percentage points in $\text{ADD}_{0.05d}$ ($83.55\% \to 87.89\%$, paired Wilcoxon $p = 3.18\times 10^{-10}$), $+4.28$ points in $2^\circ/2\,\text{cm}$ ($10.70\% \to 14.98\%$), and $+0.019$ in GNC FDI AUROC ($0.945 \to 0.964$), with its largest gains on the two harshest failure modes: \texttt{CloseTrunc} ($73.54\% \to 78.99\%$) and \texttt{EclipseGlare} ($83.40\% \to 87.80\%$), while reaching $100.0\%$ $\text{ADD}_{0.10d}$ on \texttt{EarthLimb}. Under oracle GT-RoI on \texttt{MYDATA-OrbitalStress}, PRG-GDRNet achieves the lowest overall error of all methods ($E_R=6.97^\circ$, $E_T=0.0486\,\text{m}$, $S_{\mathrm{pose}}=0.1532$).

Second, comparing \texttt{Old GAP (B3)} across Table~\ref{tab:mydata} and Table~\ref{tab:main_hil} exposes a vital methodological lesson: on synthetic-to-synthetic \texttt{MYDATA-OrbitalStress} (rendered from the same Blender material shaders), unguided attention (\texttt{Old GAP}) appears nearly on par with PRG-GDRNet ($S_{\mathrm{pose}}=0.1594$ vs.\ $0.1614$, though trailing by $-1.47\%$ in $\text{ADD}_{0.05d}$ and $-0.023$ in FDI AUROC). Yet when deployed across real optical camera gaps on SPEED+ and SHIRT (Table~\ref{tab:main_hil}), \texttt{Old GAP} collapses behind even plain GDRNPP by $+0.025$--$0.178$ $S_{\mathrm{pose}}$, whereas PRG-GDRNet excels across \emph{both} synthetic orbital hazards and real HIL optical testbeds.

\subsection{Zero-GT GNC Reliability Calibration and Fault Detection}
\label{subsec:gnc_fdi}

\begin{figure*}[tbp]
    \centering
    \includegraphics[width=\textwidth]{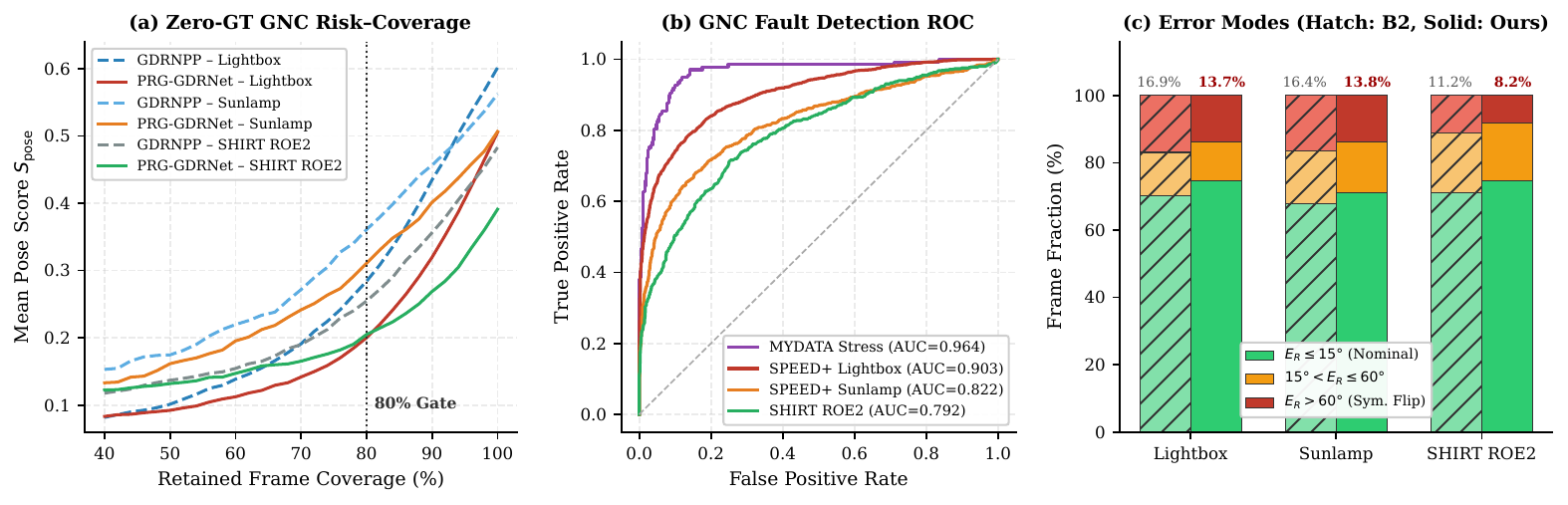}
    \caption{Zero-GT runtime GNC safety evaluation under real FCOS detections. \textbf{(a)} Risk-coverage curves showing mean $S_{\mathrm{pose}}$ as frames are gated purely by $c_{\mathrm{GNC}}$ (vertical line at $80\%$ coverage). \textbf{(b)} Fault detection and isolation (FDI) ROC curves of PRG-GDRNet for flagging hazardous errors ($E_R > 10^\circ$ or $e_t > 0.10$) without ground truth. \textbf{(c)} Pose error-mode breakdown comparing GDRNPP (hatched) vs.\ PRG-GDRNet (solid), highlighting consistent reductions in catastrophic symmetry flips ($E_R > 60^\circ$).}
    \label{fig:gnc}
\end{figure*}

Table~\ref{tab:gnc} and Fig.~\ref{fig:gnc} evaluate PRG-GDRNet's zero-GT runtime confidence $c_{\mathrm{GNC}}$ (Eq.~\eqref{eq:c_gnc}) as an onboard GNC measurement gate under real FCOS detections.

\begin{table}[tbp]
    \centering
    \caption{Zero-GT runtime GNC Risk-Coverage and Fault Detection (FDI) evaluation under real FCOS detections. Retaining the top 80\% frames ranked purely by $c_{\mathrm{GNC}}$ reduces mean pose error by $39\%$--$62\%$ with zero ground truth.}
    \label{tab:gnc}
    \scriptsize
    \setlength{\tabcolsep}{3pt}
    \resizebox{\linewidth}{!}{%
    \begin{tabular}{@{}ll|cccc@{}}
        \toprule
        \textbf{Benchmark (FCOS)} & \textbf{Model} & $S@100\%$ & $S@80\%\downarrow$ & $\text{FDI}\uparrow$ & $E_R{>}60^\circ$ \\
        \midrule
        \multirow{2}{*}{SPEED+ Lightbox}
        & GDRNPP & 0.6013 & 0.2841 & 0.922 & 16.9\% \\
        & \textbf{PRG-GDRNet} & \textbf{0.5052} & \textbf{0.2003} & 0.903 & \textbf{13.7\%} \\
        \midrule
        \multirow{2}{*}{SPEED+ Sunlamp}
        & GDRNPP & 0.5622 & 0.3610 & 0.848 & 16.4\% \\
        & \textbf{PRG-GDRNet} & \textbf{0.5064} & \textbf{0.3106} & 0.822 & \textbf{13.8\%} \\
        \midrule
        \multirow{2}{*}{SHIRT ROE2}
        & GDRNPP & 0.4828 & 0.2556 & 0.861 & 11.2\% \\
        & \textbf{PRG-GDRNet} & \textbf{0.3909} & \textbf{0.2050} & 0.792 & \textbf{8.2\%} \\
        \midrule
        \multirow{2}{*}{MYDATA Stress}
        & GDRNPP & 0.1882 & 0.0730 & 0.945 & 2.9\% \\
        & \textbf{PRG-GDRNet} & \textbf{0.1614} & \textbf{0.0619} & \textbf{0.964} & \textbf{2.1\%} \\
        \bottomrule
    \end{tabular}}
\end{table}

Across all four real HIL and orbital stress benchmarks, PRG-GDRNet dominates the entire risk-coverage Pareto frontier (Fig.~\ref{fig:gnc}a). Simply gating out the bottom $20\%$ frames ranked solely by zero-GT $c_{\mathrm{GNC}}$ drives mean pose error down from $0.5052 \to 0.2003$ ($-60.4\%$) on SPEED+ \texttt{lightbox}, $0.5064 \to 0.3106$ ($-38.7\%$) on SPEED+ \texttt{sunlamp}, $0.3909 \to 0.2050$ ($-47.6\%$) on SHIRT \texttt{roe2}, and $0.1614 \to 0.0619$ ($-61.6\%$) on \texttt{MYDATA-OrbitalStress}, substantially outperforming GDRNPP at every operating coverage level while simultaneously reducing catastrophic symmetry flips ($E_R > 60^\circ$) by $2.6$--$3.2$ percentage points across all three HIL testbeds (Fig.~\ref{fig:gnc}c).

\section{Discussion}
\label{sec:discussion}

\subsection{Why Synthetic-Only Validation Misleads Generic Attention Design}
\label{subsec:disc_attn}

A central finding of this work is the divergence between synthetic-only and HIL evaluations of generic attention modules. On \texttt{MYDATA-OrbitalStress}—whose test frames share the underlying physically based Blender material pipeline with training—unguided attention (\texttt{Old GAP}) improves over GDRNPP. However, on real physical cameras (\texttt{SPEED+} and \texttt{SHIRT}), \emph{all three} unguided appearance-attention controls (\texttt{Old GAP}, \texttt{CBAM}, and \texttt{CoordAtt}) underperform PRG-GDRNet and frequently underperform the unadorned GDRNPP baseline. Because generic attention gates compute weights directly from feature amplitudes trained on synthetic shading, they amplify domain-specific synthetic specular highlights that invert or saturate under real TRON lamps. In contrast, PRG-GDRNet constrains spatial modulation through analytic affine-illumination-invariant cues (IISGR), self-calibrated aleatoric error prediction (HetRel), and perspective projection physics (PhyReproj), yielding consistent gains across both synthetic stress and physical HIL cameras.

\subsection{Error Mode Taxonomy and Long-Range Resolution Limits}
\label{subsec:disc_failure}

Inspecting Fig.~\ref{fig:gnc}c and Table~\ref{tab:main_hil} clarifies the dominant remaining failure mode across all single-frame monocular estimators on Tango: near-$180^\circ$ rotational symmetry flips ($E_R > 60^\circ$). Tango's nearly square octagonal body ($1.11\times 1.09\times 0.34\,\text{m}$) exhibits strong quasi-symmetry whenever its three small surface antennas fall into shadow or subtend fewer than 2--3 pixels at long range. This physics explains why SHIRT \texttt{roe1}—which orbits exclusively at $7.17$--$8.05\,\text{m}$—shows higher variance across seeds than \texttt{roe2} ($2.89$--$7.87\,\text{m}$), where approach geometry resolves surface asymmetries cleanly and allows PRG-GDRNet to reduce $S_{\mathrm{pose}}$ by $19\%$--$20\%$. Crucially, Fig.~\ref{fig:stratified}a--b shows that PRG-GDRNet still outperforms all baselines even in the hardest $\ge 7\,\text{m}$ and truncated strata on both \texttt{lightbox} and \texttt{sunlamp}, and its $c_{\mathrm{GNC}}$ score achieves $0.79$--$0.96$ FDI AUROC precisely because symmetry flips violate 3D-to-2D geometric self-consistency.

\subsection{Onboard GNC Integration and Compute Trade-Offs}
\label{subsec:disc_gnc}

In closed-loop orbital navigation \cite{shirt,ast_brandonisio2024}, an EKF or UKF propagates rigid-body orbital/attitude dynamics between camera frames and fuses monocular pose measurements selectively. A single undetected $180^\circ$ attitude outlier can cause irreversible filter divergence, whereas rejecting $10\%$--$20\%$ of low-confidence frames while propagating dynamics imposes negligible navigation drift. PRG-GDRNet's $c_{\mathrm{GNC}}$ provides a zero-GT gating criterion directly compatible with Mahalanobis innovation checks, cutting \texttt{lightbox} and \texttt{roe2} pose scores to $\approx 0.20$ at $80\%$ coverage. Computationally, PRG-GDRNet adds only $0.99\,\text{M}$ parameters ($+2.4\%$) and $3.2\,\text{ms}$ pose-head latency ($13.41\,\text{ms}$ / $74.6\,\text{FPS}$ on RTX 4090; $34.92\,\text{ms}$ / $28.6\,\text{FPS}$ end-to-end with FCOS), comfortably exceeding typical $1$--$10\,\text{Hz}$ spaceborne optical navigation cadences even after accounting for embedded flight-processor downscaling and INT8/FP16 quantization.

\subsection{Limitations and Future Work}
\label{subsec:disc_limits}

Three honest limitations bound the present work and motivate future research:
\begin{enumerate}
    \item \emph{Known 3D Target CAD and Metric Scale Prior.} Like all dense 3D coordinate pose networks, PRG-GDRNet assumes a known target surface mesh $\M$ and metric scale. As documented by our physical mockup audit on \texttt{MYDATA-RealLab}, a $25\%$ scale mismatch between CAD and physical mockup introduces an irreducible proportional depth bias even when rotation estimates remain accurate ($15.79^\circ$). Future extensions should incorporate online scale-ratio estimation or CAD-free shape adaptation for unknown debris.
    \item \emph{Single-Frame Synthetic-Only Regime.} To isolate architectural domain generalization cleanly, PRG-GDRNet runs strictly frame-by-frame without temporal memory or unlabeled target-domain adaptation. Coupling PRG-GDRNet's zero-GT confidence $c_{\mathrm{GNC}}$ with an adaptive UKF \cite{shirt} and optional self-supervised online adaptation on high-confidence ($c_{\mathrm{GNC}}>\tau$) flight frames is a natural next step to eliminate residual far-range symmetry flips on orbits like \texttt{SHIRT ROE1}.
    \item \emph{Detector-Induced Truncation Sensitivity.} Comparing Part A and Part B of Table~\ref{tab:main_hil} shows that real FCOS bounding-box jitter accounts for $\approx 0.15$ $S_{\mathrm{pose}}$ on \texttt{lightbox} (mainly translational center/scale noise on dimly lit frames). Jointly training illumination-invariant 2D detectors or propagating UKF-predicted RoI priors into Stage 1 will further close the gap to oracle GT-RoI performance.
\end{enumerate}

\section{Conclusion}
\label{sec:conclusion}

This paper presented PRG-GDRNet, a physics- and reliability-guided geometry-driven monocular 6D spacecraft pose estimator engineered for synthetic-to-real optical domain generalization. By integrating analytic affine-illumination-invariant structural refinement (IISGR), self-calibrated heteroscedastic geometric reliability driving log-biased patch self-attention (HetRel + RG-PGSA), and a zero-test-cost differentiable perspective reprojection loop yielding runtime zero-GT GNC confidence (PhyReproj + $c_{\mathrm{GNC}}$), PRG-GDRNet resolves the core radiometric, shadow-corruption, and fault-awareness limitations of conventional geometry-guided pose networks with only $+0.99\,\text{M}$ parameter overhead. Controlled multi-seed evaluations with a real FCOS detector across SPEED+ v2 (\texttt{lightbox}, \texttt{sunlamp}), SHIRT v1 (\texttt{roe1}, \texttt{roe2}), and the upgraded MYDATA orbital stress benchmark demonstrate substantial, statistically significant pose-error reductions ($-9.9\%$ to $-21.5\%$ $S_{\mathrm{pose}}$ across real HIL benchmarks), clear superiority over generic attention plug-ins and classical EPnP-RANSAC, and strong zero-GT fault detection ($0.79$--$0.96$ FDI AUROC) at $74.6\,\text{FPS}$ ($28.6\,\text{FPS}$ end-to-end). These capabilities establish PRG-GDRNet as a practical, fault-aware vision frontend for autonomous orbital rendezvous and on-orbit servicing.

\section*{Declaration of Competing Interest}
The authors declare that they have no known competing financial interests or personal relationships that could have appeared to influence the work reported in this paper.

\section*{Data Availability}
SPEED+ v2 and SHIRT v1 are publicly available benchmarks from the Stanford Space Rendezvous Laboratory. Code, dense supervision generation scripts, and the \texttt{MYDATA-OrbitalStress} rendering suite will be released upon publication.

\bibliographystyle{elsarticle-num}
\bibliography{references}

\end{document}